\documentclass[10pt,twocolumn,letterpaper]{article}

\usepackage[pagenumbers]{wacv}              %

\usepackage[accsupp]{axessibility}  %
\usepackage{graphicx}
\usepackage{booktabs}
\usepackage{tikz}
\usepackage{float}
\usepackage{array}
\definecolor{rulegray}{gray}{0.8}

\usetikzlibrary{positioning,calc,arrows.meta,fit,backgrounds}
\newcommand{\chg}[1]{{\color{magenta}#1}}
\renewcommand{\chg}[1]{#1}

\definecolor{wacvblue}{rgb}{0.21,0.49,0.74}
\usepackage[pagebackref,breaklinks,colorlinks,allcolors=wacvblue]{hyperref}

\def\wacvPaperID{3019}%
\def\confName{WACV}
\def\confYear{2027}

\title{Compress What You Can't Predict: \\Compressing Long Fixed-Camera Videos with a Learned Scene Prior}

\author{Finn Eitreim$^{1*}$ \quad Konnor Kooi$^{2}$ \quad Sean Allesina-McGrory$^{3*}$ \quad Scott Wehrwein$^{2}$\\
$^{1}$Eagle AI \enspace $^{2}$Western Washington University \enspace $^{3}$Boston University\\
{\tt\small finn@eagle.ai, kooik2@wwu.edu, allesis@bu.edu, wehrwes@wwu.edu}
}

\begin{document}
\AddToHookNext{shipout/foreground}{\put(0.8125in,-757pt){\parbox[t]{6.875in}{\centering\fontsize{7}{8}\selectfont
Accepted to the IEEE/CVF Winter Conference on Applications of Computer Vision (WACV) 2027. \copyright~2027 IEEE. Personal use of this material is permitted. Permission from IEEE must be obtained for all other uses, in any current or future media, including reprinting/republishing this material for advertising or promotional purposes, creating new collective works, for resale or redistribution to servers or lists, or reuse of any copyrighted component of this work in other works.}}}
\maketitle
{\renewcommand{\thefootnote}{*}\footnotetext{Work done while at Western Washington University.}}
\begin{abstract}

We study a restricted case of video compression, focusing on long, fixed-camera streams such as those captured by webcams and security cameras. When captured over long periods of time, these streams have unique redundancies and predictable structure not shared by general videos, which have been the focus of most recent compression research. In this work, we propose a generative scene prior, available to both the encoder and decoder, that predicts appearance based on diurnal and seasonal trends, leaving the compressed bitstream free to represent only less predictable phenomena. We show that straightforwardly integrating our learned prior into a traditional codec (H.266/VVC) \chg{by encoding only the residual at I-frames} yields an average BD-rate improvement of \chg{55.7}\% over the H.266/VVC baseline when compressing video from within the training timespan. Our work highlights the potential for compression efficiency gains on this class of video streams.

\end{abstract}

\section{Introduction}
\label{sec:intro}

\begin{figure*}[ht]
  \centering
  \providecommand{\tsPanelPath}{figures/madriver_52wks_main5_signed_panels/}
\providecommand{\tsPanelSep}{1pt}
\providecommand{\tsLabelSep}{3pt}
\providecommand{\tsHead}[1]{#1}
\providecommand{\tsSubhead}[1]{#1}
\providecommand{\tsRowLabel}[1]{#1}
\providecommand{\tsCaption}[1]{#1}
\makeatletter
\@ifundefined{tsgridW}{%
  \newlength{\tsgridW}\newlength{\tsgridH}\newlength{\tsgridL}%
  \newlength{\tsgridS}\newlength{\tsgridX}}{}
\makeatother
\setlength{\tsgridS}{\tsPanelSep}
\setlength{\tsgridL}{0pt}
\settowidth{\tsgridX}{\tsRowLabel{Real}}\ifdim\tsgridX>\tsgridL\setlength{\tsgridL}{\tsgridX}\fi
\settowidth{\tsgridX}{\tsRowLabel{Predicted}}\ifdim\tsgridX>\tsgridL\setlength{\tsgridL}{\tsgridX}\fi
\settowidth{\tsgridX}{\tsRowLabel{Residual}}\ifdim\tsgridX>\tsgridL\setlength{\tsgridL}{\tsgridX}\fi
\addtolength{\tsgridL}{\tsLabelSep}
\providecommand{\tsPanelWidth}{%
  \dimexpr(\linewidth-\tsgridL-8\tsgridS-0.05pt)/5\relax}
\providecommand{\tsPanelScale}{0.85}
\setlength{\tsgridW}{\tsPanelWidth}
\setlength{\tsgridW}{\tsPanelScale\tsgridW}
\setlength{\tsgridH}{1.0\tsgridW}%
\begingroup
\setlength{\tabcolsep}{\tsPanelSep}%
\renewcommand{\arraystretch}{1}%
\noindent\begin{tabular}{@{}r@{\hspace{\tsLabelSep}}ccccc@{}}
& \tsHead{Sep 20 2021} & \tsHead{Oct 8 2021} & \tsHead{Oct 20 2021} & \tsHead{Jan 18 2022} & \tsHead{Jun 28 2022} \\
& \tsSubhead{20:59} & \tsSubhead{17:00} & \tsSubhead{13:00} & \tsSubhead{08:59} & \tsSubhead{12:59} \\
\raisebox{\dimexpr0.5\tsgridH-0.5\height\relax}{\tsRowLabel{Real}} & \includegraphics[width=\tsgridW]{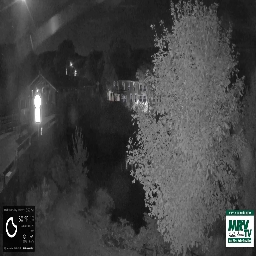} & \includegraphics[width=\tsgridW]{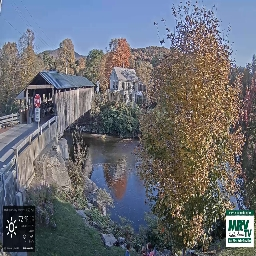} & \includegraphics[width=\tsgridW]{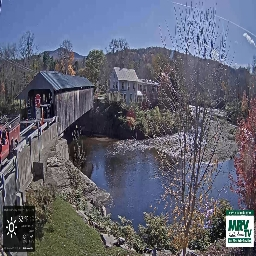} & \includegraphics[width=\tsgridW]{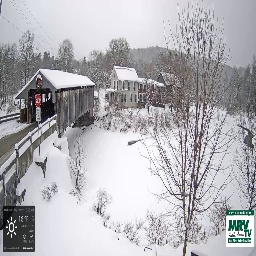} & \includegraphics[width=\tsgridW]{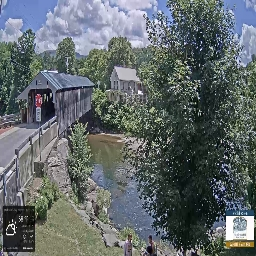} \\[\tsPanelSep]
\raisebox{\dimexpr0.5\tsgridH-0.5\height\relax}{\tsRowLabel{Predicted}} & \includegraphics[width=\tsgridW]{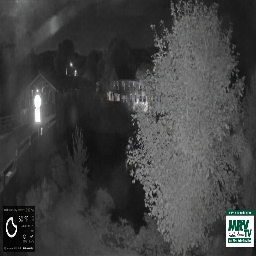} & \includegraphics[width=\tsgridW]{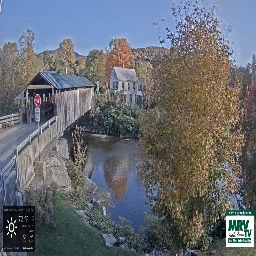} & \includegraphics[width=\tsgridW]{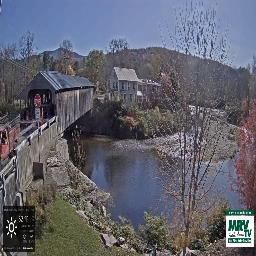} & \includegraphics[width=\tsgridW]{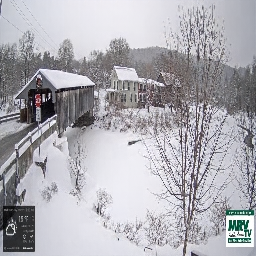} & \includegraphics[width=\tsgridW]{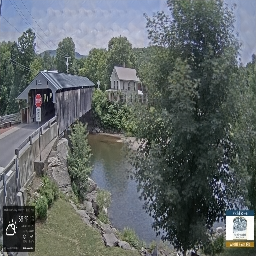} \\[\tsPanelSep]
\raisebox{\dimexpr0.5\tsgridH-0.5\height\relax}{\tsRowLabel{Residual}} & \includegraphics[width=\tsgridW]{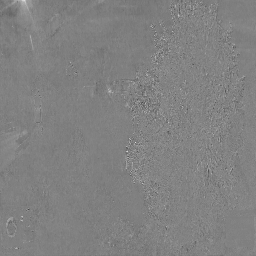} & \includegraphics[width=\tsgridW]{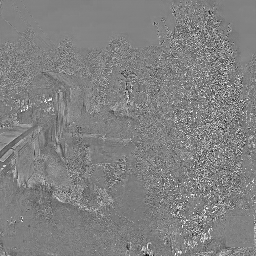} & \includegraphics[width=\tsgridW]{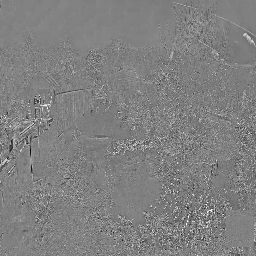} & \includegraphics[width=\tsgridW]{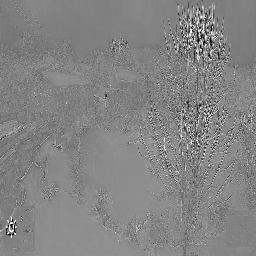} & \includegraphics[width=\tsgridW]{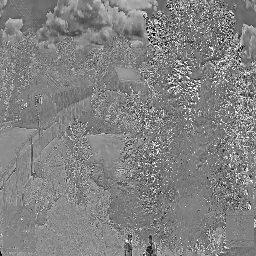} \\
\end{tabular}
\par\endgroup%

  \caption{Prior samples on MadRiver at five timestamps spanning nine months and a range of times of day. Top: real frame. Middle: the prior's prediction from the timestamp alone. Bottom: the signed luma error, where mid-gray is zero and no amplification is applied. Error appears mainly in foliage, water, and clouds, whose fine detail is not predictable from time.}
  \label{fig:madriver_pg1}
\end{figure*}

Video compression research has diversified in recent years, expanding beyond traditional transform coding techniques into neural compression.  Conditional coding \cite{li2024dcvcfm,jia2025dcvcrt,li2026ultra} and implicit neural representation (INR) methods \cite{kim2024c3} have demonstrated increasingly practical methods that outperform traditional codecs in rate-distortion performance, especially at low bitrates. 

Most work to date focuses on compressing general videos, with some notable exceptions such as screen content coding and background reference frames in the traditional transform coding space. In the neural compression space, very little work has explored specialized use cases beyond general videos. In this paper, we focus on a specific, yet still widely applicable use case: \textbf{persistent, fixed-camera video streams} such as those taken by webcams and security cameras. We argue that these video streams have unique properties that benefit from more application-specific methods. 

Fixed-camera streams are \textbf{longer} compared to general videos, often captured for days, weeks, or years at a time, making long-term storage impractical for most use cases. These videos are often either streamed but not saved, or buffered for only a short period (e.g., hours or days) before being overwritten to limit the data storage burden. 

At the same time, these videos are also more \textbf{predictable}: the new information arriving with each frame will be significantly less than in a shorter video with a moving camera. The reasons for this are twofold and complementary: longer videos have more past context, and the fixed camera makes that context much more likely to be relevant. Not only might the prior few frames help predict the next few, but the scene's appearance at a given time of day or season may help predict its appearance the next day or year.

This paper takes initial steps towards leveraging this predictability. We show that compression methods designed specifically for the long, fixed-camera use case can leverage long-term redundancies and compress long, fixed-camera videos more efficiently than the current state-of-the-art general-purpose traditional and neural compression methods. In particular, we learn a scene-specific generative prior that predicts a frame's appearance given only its timestamp, then use these predictions as side information when encoding and decoding the video.

Figure \ref{fig:madriver_pg1} illustrates the effectiveness of such a prior. The top row shows a sampling of frames from a webcam taken at different times of day and year; the middle row shows a frame predicted by our 90-million-parameter neural scene appearance prior trained on frames captured over a full year. The third row shows that the errors in the prior's prediction are small, relatively sparse, and high-frequency. Our key insight is that when compressing a sufficiently long fixed-camera video, it is worthwhile to learn such a prior so the bitstream only needs to represent the residual information not captured by the prior.

On four very long webcam datasets, we demonstrate that our approach yields significant rate-distortion improvements over recent traditional and neural compression methods when evaluated on footage from within the prior's training timespan. We believe these results demonstrate the potential for compression methods tailored to the properties of long, fixed-camera videos. Our code and datasets will be made publicly available upon publication.

\section{Related Work}
\label{sec:related}

\textbf{Traditional codecs.}
H.264/AVC \cite{wiegand2003h264}, H.265/HEVC \cite{sullivan2012hevc}, and H.266/VVC \cite{bross2021vvc} share a traditional block-based transform coding design, predicting blocks from a small buffer of recently decoded frames and encoding only the prediction error.
Several generations of these standards have included long-term reference pictures that can be used to store a static or slowly-changing background picture.  While similar in spirit to our approach, these reference frames are constructed from previously decoded frames, whereas our method learns and leverages a rich and temporally-aware model of scene appearance.

\textbf{Conditional coding.}
Neural compression techniques have emerged as a compelling alternative to traditional transform coding: neural image compression replaces the hand-designed transform with an autoencoder trained end-to-end for rate and distortion \cite{balle2018hyperprior}, while learned video compression moved from motion-compensated residual coding to conditional coding \cite{li2021dcvc}. After a sequence of refinements, DCVC-FM \cite{li2024dcvcfm} achieves state-of-the-art rate-distortion performance in this paradigm, while subsequent works have focused on closing practical gaps \cite{jia2025dcvcrt, li2026ultra} including runtime efficiency and cross-device determinism. While increasingly practical and performant, these methods are built for general videos, whereas our method learns a scene-specific model to achieve further gains on fixed-camera streams. 

\textbf{Implicit neural representations.}
Implicit neural representations have recently emerged as a promising and
distinct paradigm for video compression. These methods overfit a coordinate-based
model to each video. Early implicit video representations such as HiNeRV \cite{kwan2023hinerv}
represent a video using a global overfitted representation, but become
increasingly impractical to optimize as video duration grows. Subsequent work
builds INRs on clip-wise segments and models dependencies across segments using
predictive, autoregressive, or generative mechanisms \cite{ wang2025uarnvc, gao2025givic, gao2025pnvc}. However, the high training-time
optimization cost of fitting implicit representations remains a key bottleneck
for extremely long video streams \cite{gwilliam2026traininr}. 

\textbf{Fixed-camera video.} 
The idea of treating stationary-camera content as a special case is not new; the common theme in the literature is to maintain a background model that outlives the normal reference buffer. Background-modeling approaches build a clean background picture from previously decoded frames and place it in the long-term reference list, aiding in the prediction of static regions \cite{zhang2014background}; this was standardized in the IEEE 1857 surveillance groups \cite{zhang2013overview}, and yields large gains on surveillance content at little decoder cost. Foreground–background approaches segment and code the two streams separately \cite{wu2021foreground}, while more recent work replaces the hand-built background picture with a learned one, either synthesizing reference frames for the codec to predict from \cite{zhao_enhanced_2022} or sending background information as side information through a conditional-coding hyperprior \cite{zhao_adaptive_2025}. We share the same motivating intuition, but all of these methods derive the background from the bitstream: it is either estimated from recently decoded frames or transmitted, and must reach the decoder before the current clip can be decoded. Our prior is learned offline, shared by encoder and decoder at no bitstream cost, and indexed by absolute timestamp, generating a scene-appropriate prediction for any frame in the stream without requiring context from past or nearby frames.

\textbf{Scene appearance manifolds.} A long line of work in computer vision has shown that the appearance of a static outdoor scene over long timescales is highly structured and often admits a compact representation. Jacobs et al. \cite{jacobs2007amos} showed that dominant principal components in long webcam sequences are strongly correlated with time of day, while also revealing structured longer-term variation due to weather and seasonal change. Sunkavalli et al. \cite{sunkavalli2007factored} decomposed outdoor time-lapse video into compact illumination and reflectance components, and Lalonde et al.'s Webcam Clip Art \cite{lalonde2009webcam} used long-term webcam observations to retrieve and transfer plausible outdoor illumination conditions. Related work on time-of-day hallucination \cite{shih2013dataDriven}, long-term visual change in large photo collections \cite{martinbrualla2015timelapse}, outdoor illumination estimation \cite{holdgeoffroy2017deepoutdoor}, and neural scene representations with per-image appearance embeddings \cite{martinbrualla2021nerfw} further supports the view that much of outdoor scene appearance variation can be modeled with a low-dimensional combination of illumination, temporal context, and residual transient effects. Most closely related to our approach is TL-GAN by Härkönen et al. \cite{harkonen2022tlgan}, which synthesizes timelapse videos by learning independent representations tied to time of day, season, and random components such as weather. Our scene prior draws inspiration from this work, using a multi-timescale approach that relies on learned embeddings in place of the sinusoidal encodings from \cite{harkonen2022tlgan}. To our knowledge, our work is the first to apply a time-conditioned scene appearance model to video compression.

\section{Method}
\label{sec:method}

\begin{figure*}[t]
    \centering
    \resizebox{\linewidth}{!}{\input{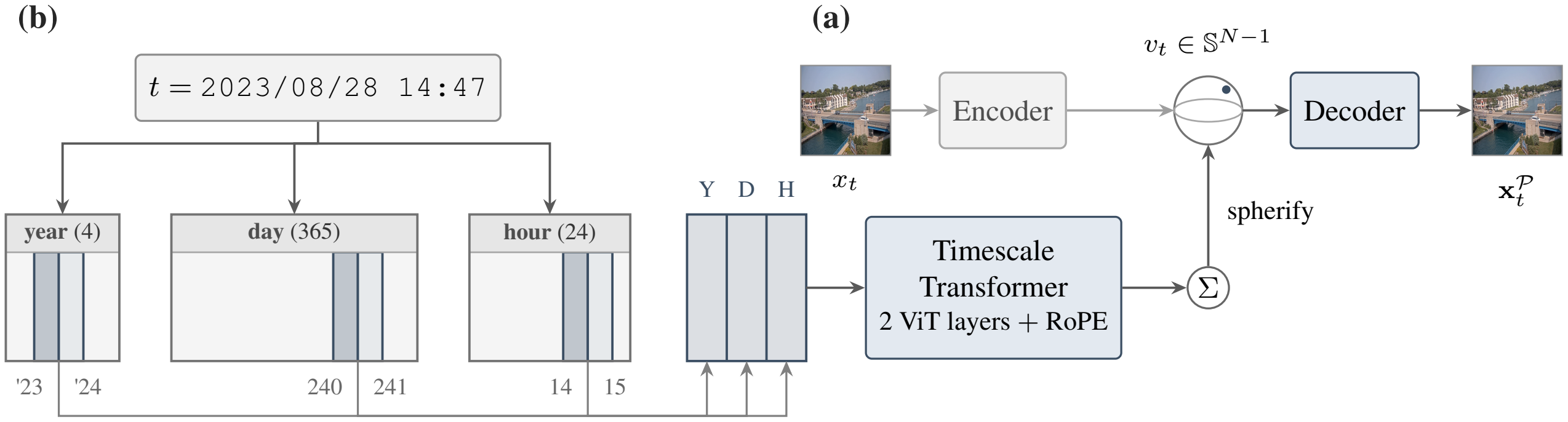}}
    \caption{Overview of our scene appearance prior model. (a) We begin by pretraining a Sphere Encoder \cite{yue2026sphere} (upper right) on frames from the scene. (b) A time-conditioned prior is trained to generate a point in latent space that matches an input timestamp. Given a timestamp $t$, we linearly interpolate year, day-of-year, and hour-of-day embedding vectors from a learned codebook. These three vectors are processed by a small transformer model, summed, and spherified to produce a point in the sphere encoder's latent space.}
    \label{fig:prior}
\end{figure*}

Our method is based on the key insight that for long, fixed-camera videos it is worthwhile to learn a time-based prior model of scene appearance that can be shared by the encoder and decoder. To instantiate this idea, we need two components: a  prior model that predicts scene appearance given a timestamp, and a mechanism for incorporating this prediction into the video coding process.  We begin by describing the architecture and training of our prior appearance model, then propose two ways to incorporate the prior model into a video coding pipeline.

\subsection{Learning a Scene Appearance Prior}

Our goal is to learn a mapping $\mathcal{P}$ from a timestamp $t$ to a predicted frame $\mathbf{x}^\mathcal{P}_t$. We base our prior model on the Sphere Encoder of Yue et al. \cite{yue2026sphere}, with a novel time conditioning mechanism. Because we ultimately synthesize frames from timestamps rather than from encoded frames, we require the decoder to produce a valid image for any point in latent space; the sphere encoder's uniformly covered spherical latent space provides this property. Furthermore, it generates in a single deterministic forward pass, which is required since the model will be used at both encoding and decoding stages. 
 
The prior model is trained in two phases: first, the autoencoder is trained on a sample of frames from the video to embed and decode frames in the spherical latent space. Next, we freeze the decoder and train a time embedding module to map a timestamp to a point in spherical latent space. The completed generative prior model excludes the encoder, mapping the timestamp into latent space and then decoding to a frame using the frozen decoder.

Our timestamp embedding approach draws inspiration from the observations of Härkönen et al. \cite{harkonen2022tlgan} that many time-dependent phenomena can be modeled periodically as diurnal or seasonal effects. Our approach is similar in spirit to theirs, which uses sinusoidal embedding for each timescale; in contrast, our timestamp embedding module jointly learns a codebook of time-indexed embeddings. We learn embeddings at three timescales: hour-of-day, day-of-year, and year. The first two of these are periodic, with embedding vector lookup wrapping around at the day and year boundaries, respectively. The year embedding is padded beyond the entire extent of the dataset, and serves to represent aperiodic long-term changes.

The complete timestamp embedding module is illustrated in Figure \ref{fig:prior}.  Given a timestamp, a vector is linearly interpolated from the codebook for each timescale. These embedding vectors are processed by a 2-layer transformer, whose output is summed across the three timescale tokens and spherified to yield a vector in the sphere encoder's latent space.

In more detail, each timescale $\ell$ is defined by a pair of periods: a slow period
$T^{\text{slow}}_\ell$ that defines the wrap-around period, and a fast period
$T^{\text{fast}}_\ell$ that defines the bin width (e.g.\ for the hour-in-day scale,
$T^{\text{slow}} = 86{,}400\,$s and $T^{\text{fast}} = 3{,}600\,$s). For a
timestamp $t$, given in seconds from the start of the dataset, we compute the
position within the slow period ($r$), the surrounding bin index ($i$), and the fractional
progress through that bin ($\alpha$):
\begin{equation}
    r = t \bmod T^{\text{slow}}_\ell, \qquad
    i = \left\lfloor r / T^{\text{fast}}_\ell \right\rfloor, \qquad
    \alpha = \frac{r \bmod T^{\text{fast}}_\ell}{T^{\text{fast}}_\ell},
\end{equation}
and blend the two neighboring embedding vectors from the level's table
$E_\ell \in \mathbb{R}^{B_\ell \times d}$:
\begin{equation}
    e_\ell(t) = (1 - \alpha)\, E_\ell[i] \;+\; \alpha\, E_\ell[(i+1) \bmod B_\ell].
\end{equation}
The $\bmod$ in the $i + 1$ index makes the timescales cyclic: for example, a timestamp at 23:30 would interpolate between the $23$ hour bin and the $0$ hour bin with equal weight; the day-of-year timescale operates similarly, wrapping from the end to the beginning of the year. For the year timescale, we disable this periodicity by padding the embeddings with an additional year on either end, so a date in the final year of the dataset's timespan (e.g., 2024) will be mixed with a 2025 bin even if no data from 2025 exists. 

This learned embedding design directly models periodic diurnal (hour-of-day) and seasonal (day-of-year) effects and global, long-term effects (year timescale). The parameter cost of this approach is low and scales trivially: the embeddings are comprised of 24 hourly, 365 daily, and $Y+2$ yearly vectors, where $Y$ is the number of years the dataset spans. In our experiments we set the embedding vector dimension at $512$.

\textbf{Implementation and training details. }
The Timescale transformer is two pre-norm transformer encoder \cite{vaswani2017attention} layers (8 heads, head dim 64, SiLU MLP) with QK-norm \cite{dehghani2023vit22b} and RoPE \cite{su2024roformer} over the timescale axis. Tokens are summed and projected onto the latent $N$-sphere.

We train the autoencoder for 25 epochs with the Muon optimizer \cite{jordan2024muon} for all 2D parameters except input and output projections and AdamW for the rest (biases, norms, embeddings).  We train the prior model with a frozen decoder from the autoencoder for 25 epochs with the same optimizer setup. The dimension of the learned timestamp embedding vectors is 512. For Bridge, MadRiver, and Rane, all experiments are trained on one million frames, or a $1:950$ sparsity ratio for our 30fps training sets spanning 52 weeks; for Reef, we train on 250k frames, or a $1:580$ sparsity ratio, spanning 8 weeks.

\begin{figure}
    \centering
    \resizebox{\columnwidth}{!}{\input{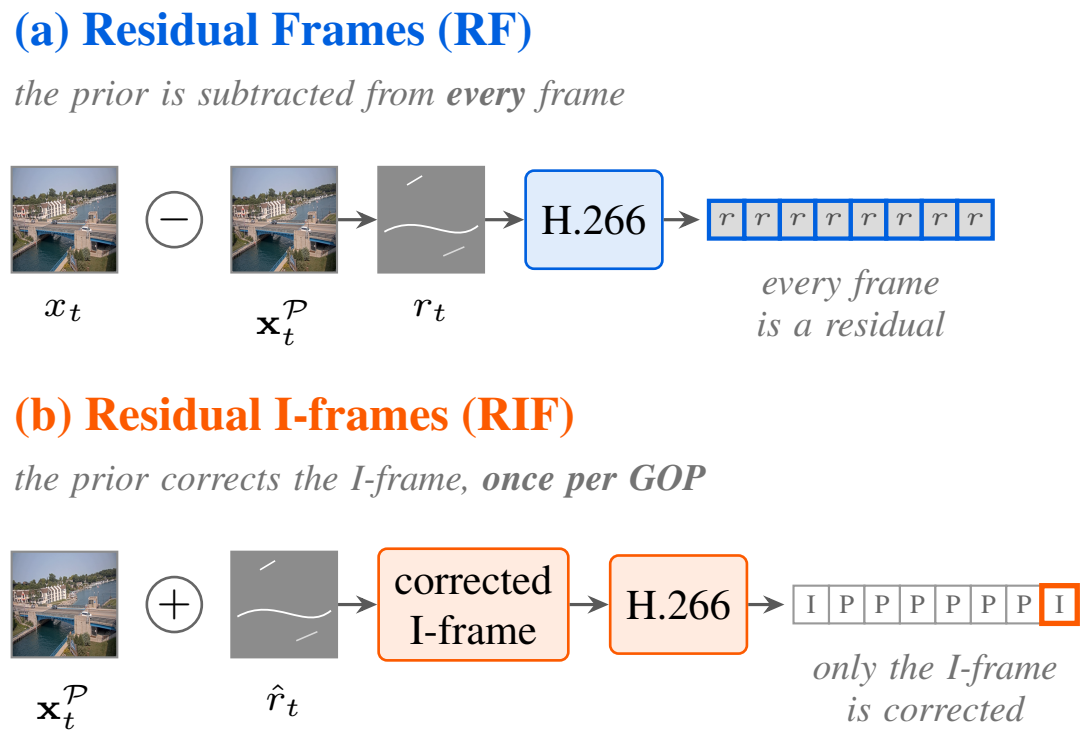}}
    \caption{Two methods for encoding using the prior; both methods integrate with a standard H.266 codec. (a)~\textbf{Residual Frames (RF)} encodes the residual for \emph{every} frame of the video. (b)~\textbf{Residual I-frames (RIF)} encodes the residual only at the I-frames, transparently reconstructing the original before using it for prediction of surrounding frames.}
    \label{fig:coding}
\end{figure}

\subsection{Compressing Videos with a Scene Prior}

To demonstrate the value of a learned scene prior in compression, we opted to incorporate the prior predictions into a traditional codec, using H.266/VVC as the current state-of-the-art in traditional hybrid video coding. Integrating with a standard codec has numerous advantages in practical deployment and efficiency, though integrating learned priors into modern neural compression paradigms is clearly an interesting direction for future work.

Our prior model learns a mapping from a timestamp $t$ to a predicted frame at that time $\mathcal{P}(t)$. \chg{We propose Residual I-frames (RIF) as a way to incorporate our prior prediction into an off-the-shelf implementation of VVC, and compare it to a simpler variant, Residual Frames (RF), that applies the prior to every frame.}

\textbf{Residual Frames (RF)}: \chg{As a simpler variant, for} each frame $\mathbf{x}_t$ of the input video $\mathbf{X}$, compute the residual with the prior prediction $\mathbf{r}_t = \mathbf{x}_t - \mathcal{P}(t) + 0.5$, with the 0.5 offset added to shift the domain to account for the signed nature of the residual. These residual frames are assembled into a residual video $\{ \mathbf{r}_1, \mathbf{r}_2, \ldots, \mathbf{r}_N\}$, which is then encoded using the standard VVC encoder. At decoding time, the residual video is decoded and each output frame is reconstructed by adding the prior prediction back in: $\mathbf{\hat{x}}_t = \mathbf{\hat{r}}_t - 0.5 + \mathcal{P}(t)$.

\textbf{Residual I-frames (RIF)}: \chg{Our proposed method is} based on the intuition that modern hybrid codecs like VVC are already highly effective at encoding short-term redundancies, \chg{so it uses} the prior prediction only for intra frames, allowing the VVC codec to handle the P- and B-frames as usual. In this approach we compute $\mathbf{r}_t$ only for $t$ that will be stored as intra frames. For these frames, only $\mathbf{r}_t$ is encoded into the bitstream, but the encoder and decoder both use the corrected frame $\mathbf{\hat{r}}_t - 0.5 + \mathcal{P}(t)$ in their predictive coding/decoding of the nearby P- and B-frames.

Because our prior generates frames deterministically from interpolated learned timestamp embeddings, the predictions vary smoothly over short timespans. This makes it unnecessary to generate every single frame from scratch. Instead, we generate one predicted frame per second (30 frames) of video and linearly interpolate between the predicted frames as needed.

\section{Evaluation}
\label{sec:eval}

\subsection{Datasets}
\label{sec:eval:data}

We evaluate our method on four publicly available webcam streams that were scraped continuously for multiple years: Bridge, MadRiver, Rane, and Reef. In all experiments in this paper, we operate on frames resized to $256 \times 256$.

\begin{figure}[ht]
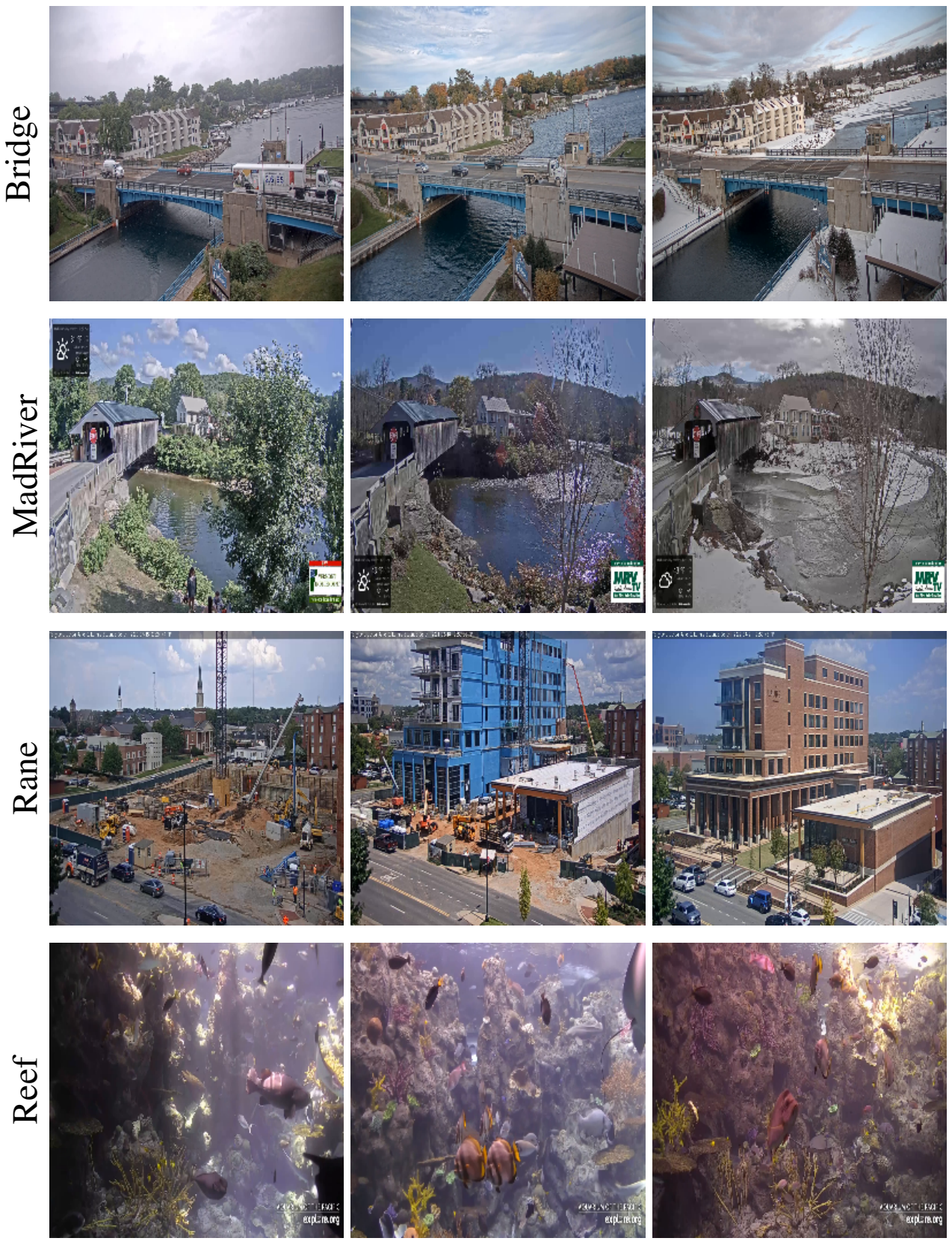

    \centering
    \providecommand{\tsPanelPath}{figures/samples_across_window_3_panels/}
\providecommand{\tsPanelSep}{1pt}
\providecommand{\tsLabelSep}{3pt}
\providecommand{\tsHead}[1]{\small #1}
\providecommand{\tsSubhead}[1]{\scriptsize\textcolor[gray]{0.35}{#1}}
\providecommand{\tsRowLabel}[1]{\rotatebox{90}{\small #1}}
\providecommand{\tsCaption}[1]{\scriptsize\textcolor[gray]{0.35}{#1}}
\makeatletter
\@ifundefined{tsgridW}{%
  \newlength{\tsgridW}\newlength{\tsgridH}\newlength{\tsgridL}%
  \newlength{\tsgridS}\newlength{\tsgridX}}{}
\makeatother
\setlength{\tsgridS}{\tsPanelSep}
\setlength{\tsgridL}{0pt}
\settowidth{\tsgridX}{\tsRowLabel{Bridge}}\ifdim\tsgridX>\tsgridL\setlength{\tsgridL}{\tsgridX}\fi
\settowidth{\tsgridX}{\tsRowLabel{MadRiver}}\ifdim\tsgridX>\tsgridL\setlength{\tsgridL}{\tsgridX}\fi
\settowidth{\tsgridX}{\tsRowLabel{Rane}}\ifdim\tsgridX>\tsgridL\setlength{\tsgridL}{\tsgridX}\fi
\settowidth{\tsgridX}{\tsRowLabel{Reef}}\ifdim\tsgridX>\tsgridL\setlength{\tsgridL}{\tsgridX}\fi
\addtolength{\tsgridL}{\tsLabelSep}
\providecommand{\tsPanelWidth}{%
  \dimexpr(\linewidth-\tsgridL-4\tsgridS-0.05pt)/3\relax}
\setlength{\tsgridW}{\tsPanelWidth}
\setlength{\tsgridH}{1.0\tsgridW}%
\begingroup
\setlength{\tabcolsep}{\tsPanelSep}%
\renewcommand{\arraystretch}{1}%
\noindent\begin{tabular}{@{}r@{\hspace{\tsLabelSep}}ccc@{}}
\raisebox{\dimexpr0.5\tsgridH-0.5\height\relax}{\tsRowLabel{Bridge}} & \includegraphics[width=\tsgridW]{\tsPanelPath r0c0.png} & \includegraphics[width=\tsgridW]{\tsPanelPath r0c1.png} & \includegraphics[width=\tsgridW]{\tsPanelPath r0c2.png} \\[\tsPanelSep]
\raisebox{\dimexpr0.5\tsgridH-0.5\height\relax}{\tsRowLabel{MadRiver}} & \includegraphics[width=\tsgridW]{\tsPanelPath r1c0.png} & \includegraphics[width=\tsgridW]{\tsPanelPath r1c1.png} & \includegraphics[width=\tsgridW]{\tsPanelPath r1c2.png} \\[\tsPanelSep]
\raisebox{\dimexpr0.5\tsgridH-0.5\height\relax}{\tsRowLabel{Rane}} & \includegraphics[width=\tsgridW]{\tsPanelPath r2c0.png} & \includegraphics[width=\tsgridW]{\tsPanelPath r2c1.png} & \includegraphics[width=\tsgridW]{\tsPanelPath r2c2.png} \\[\tsPanelSep]
\raisebox{\dimexpr0.5\tsgridH-0.5\height\relax}{\tsRowLabel{Reef}} & \includegraphics[width=\tsgridW]{\tsPanelPath r3c0.png} & \includegraphics[width=\tsgridW]{\tsPanelPath r3c1.png} & \includegraphics[width=\tsgridW]{\tsPanelPath r3c2.png} \\
\end{tabular}
\par\endgroup%

    \caption{Our four datasets, sampled evenly across the full capture period (all frames near 13:00 local). The camera is static, while the scenes undergo various transformations: Rane goes from an empty lot to a finished building, Bridge and MadRiver cycle through the seasons, and Reef shows mostly short-term foreground variations with diurnal lighting changes.}
    \label{fig:datasets}
\end{figure}

Figure \ref{fig:datasets} shows sample frames from each dataset. Bridge views a drawbridge over a channel with a row of houses along the river. The scene exhibits strong seasonal changes, ranging from open water and sailboats in summer to full snow cover in January, as well as occasional opening of the drawbridge. MadRiver looks down on a covered bridge and the river below it, surrounded by trees; most of the dynamics in this scene are slow and cyclic, such as leaves turning and the river freezing and thawing. Rane views the construction of a building across a city street, with construction progressing throughout the full year of the training span. The construction of the building represents long-term aperiodic changes, while the day-to-day construction shows considerable higher-frequency activity. Reef is a live aquarium camera with constantly moving fish. This dataset is indoors and does not exhibit seasonal changes, while the swimming fish are random and unpredictable, making it a difficult case in the sense that the prior has little to learn except a static background. 

\subsubsection{Data Splits}
\begin{figure}[t]
  \centering
  \resizebox{\columnwidth}{!}{\input{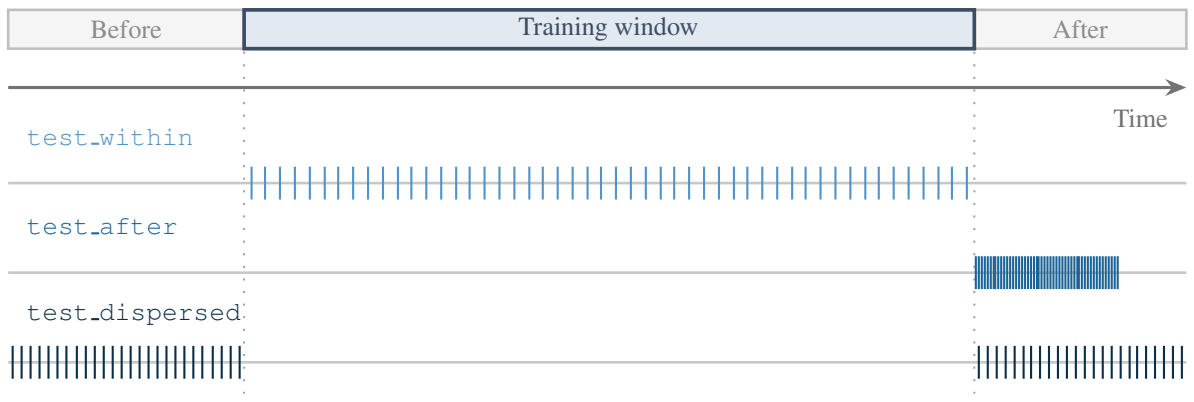}}
  \caption{Each dataset is partitioned into a training window and three disjoint evaluation pools of 50 clips (42 for Reef's \texttt{test\_after}) $\times$ 1000 frames; every tick is one clip. \texttt{test\_within} is sampled from the training videos and is therefore in-distribution; \texttt{test\_after} covers a short stretch immediately after the training window closes; \texttt{test\_dispersed} is spread over all non-train time, on both sides of the window.}
  \label{fig:splits}
\end{figure}

Each dataset is partitioned by time into one training set and three evaluation sets. The training set is a random sample of frames drawn from a training timespan: one million frames for Bridge, MadRiver, and Rane, and 250{,}000 for Reef. The prior is trained using only single frames, not contiguous clips. The evaluation sets each contain 50 clips (except 42 for Reef's \texttt{test\_after}) of 1000 contiguous frames, and are disjoint from each other. The evaluation sets are sampled uniformly across three different timespans selected to test generalization relative to the training timespan:
\begin{itemize} 
\item \texttt{test\_within} is sampled from inside the training timespan to measure truly in-distribution performance.
\item \texttt{test\_after} is sampled from the videos immediately following the training window to measure near-term generalization. 
\item \texttt{test\_dispersed} is sampled uniformly from outside the other two timespans, both before and after the training window, to measure longer-horizon generalization.
\end{itemize}
Figure \ref{fig:splits} illustrates the data splits, and Table~\ref{tab:datasets} details the specific windows used for our datasets.  Bridge, MadRiver, and Rane each train on 52 weeks, so the prior sees a full seasonal cycle once. Reef trains on 8 weeks and does not, so in that dataset the day-of-year timescale is effectively aperiodic. 

\begin{table}[t]
\centering
\footnotesize
\setlength{\tabcolsep}{4pt}
\begin{tabular}{lrccc}
\toprule
Dataset & Frames & Train window & After & Dispersed span \\
\midrule
Bridge   & 1.0M  & 2021-04 -- 2022-04 & 4\,wk & 2020-07 -- 2023-02 \\
MadRiver & 1.0M  & 2021-09 -- 2022-09 & 4\,wk & 2020-07 -- 2023-02 \\
Rane     & 1.0M  & 2021-06 -- 2022-06 & 4\,wk & 2020-07 -- 2022-09 \\
Reef     & 0.25M & 2020-10 -- 2020-11 & 1\,wk & 2020-07 -- 2021-04 \\
\bottomrule
\end{tabular}
\caption{Training set size and evaluation windows for Bridge, MadRiver, Rane, and Reef.}
\label{tab:datasets}
\end{table}

\subsection{Baseline Methods}

We compare our approach against three alternative codecs. 
H.266/VVC~\cite{bross2021vvc} represents the current state of the art in standardized traditional video codecs; we chose DCVC-FM~\cite{li2024dcvcfm} as a representative of the conditional coding paradigm; finally, we compare against HiNeRV~\cite{kwan2023hinerv}, a video-specific INR-based method. 
For H.266/VVC we use VVenC 1.15.0~\cite{wieckowski2021vvenc}, the open production encoder from Fraunhofer HHI, with decoding through VVdeC~\cite{wieckowski2020vvdec}. The VVC baseline as well as our methods that leverage VVC use the \textit{slower} preset, which optimizes for compression efficiency rather than runtime efficiency. For DCVC-FM and HiNeRV, we use the authors' reference implementations~\cite{dcvcfmcode,hinervcode}. For all codecs, including our own methods, we use an intra period of 32 frames, following the test conditions released with DCVC-FM. Quantization parameters are not comparable across codecs so we sweep each codec over a range that produces overlapping bitrates.

The prediction structure varies among the evaluated codecs. VVC, and thus also our methods leveraging it, runs in random access mode with hierarchical B-frames, allowing it to reference frames in both directions. DCVC-FM is causal by design and cannot look ahead. We do not restrict VVC to low delay because VVenC's low delay mode permits only a single keyframe at the start of the sequence, in conflict with the 32-frame intra period. 
HiNeRV uses an entirely different paradigm, representing the entire clip with a single network rather than using predictive coding.

\textbf{Accounting for the model weights.} Like HiNeRV, our method includes trained model weights as part of the encoding. However, since our model is trained once per scene rather than once per clip, we do not include its size in the bits per pixel calculation of each individual clip. Rather, consistent with convention in evaluating INR-based methods, we amortize the model weight cost across the entire training window. For our target use case of long video streams, this contributes a negligible cost to the overall bpp: when encoding the entire training timespan of 1 year, our 90M-parameter model adds $2.3 \times 10^{-5}$ bpp, less than $2\%$ of the overall storage cost even at the lowest bitrates.

\section{Results and Discussion}
\label{sec:results}

\begin{table*}[t]
\centering
\small
\caption{BD-rate (\%) computed on PSNR against the H.266 anchor, per scene and per split, using a cubic-polynomial fit (the classic Bjontegaard interpolant). Negative is better, best per column in bold. Each cell is the mean over per-clip BD-rates. The three splits name how far the clips sit from the training window: within = sampled inside it, after = the videos immediately following it, dispersed = spread uniformly over all time outside it.}
\label{tab:t1a_main_results_(psnr)}
\begin{tabular}{lrrr!{\color{rulegray}\vrule}rrr!{\color{rulegray}\vrule}rrr!{\color{rulegray}\vrule}rrr}
\toprule
Method & \multicolumn{3}{c}{Bridge} & \multicolumn{3}{c}{MadRiver} & \multicolumn{3}{c}{Rane} & \multicolumn{3}{c}{Reef} \\
\cmidrule(lr){2-4} \cmidrule(lr){5-7} \cmidrule(lr){8-10} \cmidrule(lr){11-13}
 & within & after & \multicolumn{1}{r}{disp.} & within & after & \multicolumn{1}{r}{disp.} & within & after & \multicolumn{1}{r}{disp.} & within & after & disp. \\
\midrule
H.266 & 0.0 & 0.0 & 0.0 & 0.0 & \textbf{0.0} & \textbf{0.0} & 0.0 & 0.0 & 0.0 & 0.0 & \textbf{0.0} & \textbf{0.0} \\
DCVC-FM & +9.8 & +11.9 & +9.2 & +12.0 & +12.5 & +9.5 & +14.4 & +14.6 & +18.5 & +5.8 & \chg{+2.5} & \chg{+2.1} \\
HiNeRV & -11.7 & \textbf{-9.7} & \textbf{-13.9} & +3.7 & +5.0 & +11.5 & -8.0 & \textbf{-2.8} & \textbf{-8.8} & +5.3 & +5.8 & +6.8 \\
Residual Frames (RF) & -47.7 & +34.6 & +73.5 & -45.3 & +39.9 & +70.2 & -55.7 & +20.5 & +64.3 & -37.3 & +49.9 & +68.7 \\
Residual I-frames (RIF) & \textbf{-58.0} & +27.5 & +59.6 & \textbf{-55.1} & +30.3 & +46.5 & \textbf{-68.0} & +1.6 & +42.6 & \textbf{-41.8} & +23.3 & +27.0 \\
\bottomrule
\end{tabular}
\end{table*}

Table~\ref{tab:t1a_main_results_(psnr)} reports BD-rate on the three evaluation
sets, using H.266/VVC as the anchor. Across the four
datasets 
\chg{RIF outperforms all other methods significantly for in-distribution data (evaluated by \texttt{test\_within}), at an average of $-55.7\%$
BD-rate followed by RF at $-46.5\%$. RF is based on similar principles but applies the prior to every frame rather than only I-frames, and performs worse inside the training timespan. These
results hold across several quality metrics, including SSIM, MS-SSIM, and VMAF (on VMAF the two methods are within about 1.5 points of each other);}
tables with BD-rate computed with these metrics are included in
the supplementary material.

Figure~\ref{fig:rd_rane} shows the full rate-distortion curves for the Rane scene. \chg{RIF and RF both perform well against the other methods through a wide range of bitrates.} Curves for the other datasets show similar trends and are included in the supplementary material.

\begin{figure}[t]
  \centering
  \includegraphics[width=\linewidth]{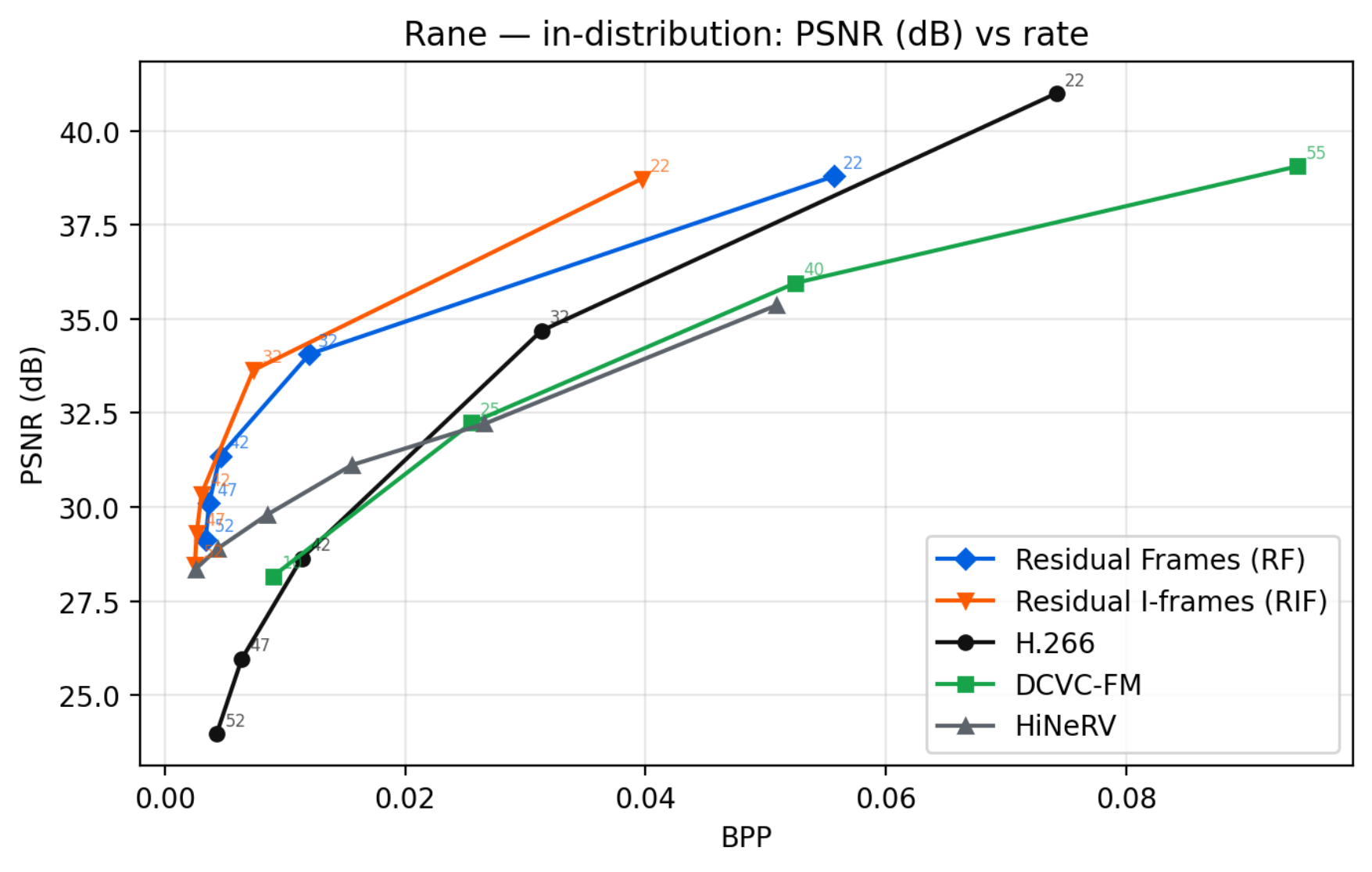}
  \caption{Rate-distortion curves for the \texttt{test\_within} clips on the Rane dataset.   Results are averaged over the 50 test clips of 1000 frames each.}
  \label{fig:rd_rane}
\end{figure}

\subsection{\chg{RIF outperforms RF}}
\chg{Using the generative prior only at I-frames is more effective than applying it to every frame. I-frames represent the bulk of the storage cost in the bitstream, and RIF removes the predictable scene appearance from exactly those frames. The key difference between the two methods is that in RIF the VVC codec operates on original frames, with I-frames reconstructed from the residuals transparently to the codec, whereas in RF the codec operates on a residual video. We hypothesize that keeping P- and B-frames in the original image space lets the codec's motion-compensated inter-frame prediction work as designed.}

\subsection{Generalization in Time} Although \chg{RIF} consistently outperforms other approaches within the training timespan, \chg{our methods do} not generalize well outside this window. Outside the training timespan, we see both H.266 and HiNeRV generally perform the best \chg{(on Reef, DCVC-FM is second only to H.266)}, with \chg{RIF and RF} seeing a significant performance penalty even in near-horizon temporal generalization (\texttt{test\_after}), and even more so on longer-term generalization (\texttt{test\_dispersed}); \chg{RIF's penalty is smaller than RF's}. Note that for these results, our methods (RF and RIF) are the only ones trained only on the training timespan; the HiNeRV models are fitted to each clip in the test set, while DCVC-FM is pretrained on general videos, and H.266 uses no learning at all. \chg{The supplemental material includes finer-grained temporal generalization results, as well as an experiment showing that a DCVC-family method fine-tuned on the training window still does not outperform RF or RIF inside the training window.}

The temporal generalization performance results highlight an interesting characteristic of our method's approach to training: INR-based methods intentionally overfit to a clip, with no ability to generalize outside the training window, while general-purpose codecs like DCVC-FM are trained to generalize to arbitrary videos. Our method sits somewhere in between---we are able to compress video outside the training timespan, but not yet as well as general-purpose methods. In future work, we hope to investigate \chg{ways to improve the prior model's} generalization, \chg{either through the design of the prior or using periodic model updates or continuous learning to keep it up-to-date.}

\subsection{Comparison to Conditional Coding} Off-the-shelf VVC outperforms DCVC-FM on all our datasets and splits, as do RIF and RF within the training timespan. We suspect this is because this data does not require the strengths of conditional coding: the advantage of predicting future frames conditioned on learned features from the past is the ability to model and predict more complex frame-to-frame activity; in our datasets, we suspect that traditional codecs' well-engineered motion-compensated prediction mechanisms are largely sufficient. Meanwhile, our method's ability to predict the coarse scene structure and appearance results in significant savings, especially across many I-frames that encode very similar pictures with no mechanism for leveraging that redundancy. That said, we believe that integrating prior predictions into a conditional coding framework is a promising direction for future work.

\subsection{Relationship to INRs} Our method can be seen as most similar in
spirit to implicit neural representations in the sense that our prior memorizes
coarse scene appearance. \chg{In BD-rate, RIF and RF outperform HiNeRV on
\texttt{test\_within}.} Furthermore, our
method comes with significant practical advantages over current INR methods for
very long video streams. To our knowledge, scaling INRs to very long video
streams remains an open problem: training times that are already expensive on
short clips may become intractable on longer clips; furthermore, model capacity
likely needs to scale with video duration to maintain quality. In contrast, our
method takes advantage of the long and repetitive nature of our datasets,
learning the scene prior from a sparse sample of frames that generalize well
within the training timespan.

\subsection{Timestamp Embedding Ablation}

\begin{table}
  \centering
  \begin{tabular}{lrr}
    \toprule
    Split & BD-rate (\%) & BD-PSNR (dB) \\
    \midrule
    Within      & $+26.3$ & $-0.56$ \\
    After     & $+80.1$ & $-2.74$ \\
    Dispersed  & $+12.7$ & $-0.39$ \\
    \bottomrule
  \end{tabular}
  \caption{BD comparison of timestamp embedding methods within the RF method on the Rane Dataset. The anchor is our proposed timestamp embedding codebook, while the comparison method uses TL-GAN's sinusoidal embedding. The sinusoidal embeddings result in higher rate and lower PSNR than our method across all evaluation sets.}
  \label{tab:prior-embedding-bd}
\end{table}

Our prior model draws inspiration from TL-GAN \cite{harkonen2022tlgan} in its use of several timescales, some periodic, to learn slowly-varying temporal effects in the scene. Whereas their method uses a sinusoidal embedding of the timestamp per timescale, we learn a codebook of timescale embedding vectors that are interpolated and passed into a timestamp embedding model. To validate the effectiveness of this design, we compared our method against a version using the TL-GAN embedding in place of our timescale codebook. Table \ref{tab:prior-embedding-bd} gives BD-rate for the TL-GAN embedding approach vs. our embedding as the anchor, using the RF compression method. Across all evaluation splits, the timescale codebook provides a significant advantage in terms of BD-rate and BD-PSNR over the TL-GAN embeddings. We believe that in the context of memorizing the dynamics of a particular scene---shared by both TL-GAN and our method---learning embedding vectors is more straightforward than baking those dynamics into the decoder model as required when each timescale is represented only by a sinusoidal encoding. The cost of the embedding codebook is extremely small, especially when amortized across the dataset size, and also scales well.

\subsection{Training and Encoding Runtime}

Although the present work is not focused on runtime performance, our methods are designed to be amenable to optimization towards real-time encoding and decoding.

Our prior model was trained on NVIDIA 2080Tis, taking approximately 500 GPU hours to train on the full 1-million frame training set, which spans a year for Rane, MadRiver, and Bridge (Reef: 250{,}000 frames over eight weeks). 

Encoding speeds in FPS for our methods and the VVC baseline are provided in Table \ref{tab:encodingfps}. Both of our methods and the baseline use the \texttt{slower} preset in VVenC. Our Python implementation is not optimized and could be significantly faster. Because we generate a prior frame only once per 30 video frames, frame generation is not a significant bottleneck: a prior frame is generated in about 0.84 seconds, allowing the frame generation overhead to operate at approximately 35 original video frames per second. 
\begin{table}
  \centering
  \begin{tabular}{lr}
    \toprule
    Method & Frames per Second  \\
    \midrule
    VVC Baseline      & \textbf{$21.4$} \\
    Residual I-frames  & $10.8$ \\
    Residual Frames   & $5.4$ \\
    \bottomrule
  \end{tabular}
  \caption{Encoding speed in frames per second for the VVC baseline and our methods, computed across a 50-clip test set.}
  \label{tab:encodingfps}
\end{table}

\subsection{Limitations}
Beyond the poor temporal generalization discussed above, our approach has several limitations. It applies only to long, fixed-camera videos, and the per-scene training cost is substantial: approximately 500 GPU hours for a one-year scene, with the potential for additional costs of periodic model updates needed to keep the prior current over a longer time horizon. Encoding and decoding are also computationally demanding, with a GPU required to run the 90M-parameter prior model, and our unoptimized implementation running about 2x (RIF) to 4x (RF) slower than the VVC baseline. All our experiments operate on $256\times256$ frames, and our method has not been tested at higher resolutions where runtime costs increase. Finally, we do not address cross-device determinism, though prior work (e.g., DCVC-RT \cite{jia2025dcvcrt}) demonstrates integerization techniques that should make this achievable.

\section{Conclusion}
\label{sec:conclusion}

Long, fixed-camera video streams are an interesting case for video compression because much of their appearance is predictable based on timestamp alone. We show that learning a per-scene time-conditioned prior and \chg{incorporating its predictions into the I-frames in a standard VVC encoder} yields an average BD-rate improvement of \chg{55.7}\% within the training window. 
These gains do not yet generalize beyond the training window, presenting opportunities for future work.

\paragraph{Acknowledgments} This work was supported in part by the National Science Foundation under Grant No. 2105372.
{
    \small
    \bibliographystyle{ieeenat_fullname}
    \bibliography{main}
}

\clearpage

\appendix

\section{Quality Metrics}

The main paper reports quality based on PSNR. Here we also report results based on three additional quality metrics: VMAF \cite{li2016vmaf}, SSIM \cite{wang2004ssim}, and MS-SSIM \cite{wang2003msssim}. Table \ref{tab:metrics} provides details about how each of our metrics is computed.

\begin{table*}[t]
\centering
\small
\begin{tabular}{@{}l p{0.18\textwidth} p{0.62\textwidth}@{}}
\toprule
\textbf{Metric} & \textbf{What it measures} & \textbf{How we compute it} \\
\midrule
bpp & Rate & Total compressed bitstream bits divided by total decoded pixels (\texttt{frames×H×W}). \\
\addlinespace
PSNR (dB) & Pixel-level fidelity & Channel-weighted PSNR $(6Y + U + V)/8$ in BT.601 YCbCr (full range), following DCVC-FM~\cite{li2024dcvcfm}. Y/U/V PSNR are computed separately across all frames in a clip, then combined. \\
\addlinespace
SSIM (dB) & Structural similarity & Computed on the luma (Y) channel only, following standard video-coding practice, since the luma component contains most of the structural information and contrast to which the human visual system is most sensitive. Converted to dB using $Q_{dB} = -10 \log_{10} (1-Q)$.\\
\addlinespace
MS-SSIM (dB) & Multi-scale structural similarity & Computed on the luma (Y) channel only, same convention as SSIM. Converted to dB using $Q_{dB} = -10 \log_{10} (1-Q)$.\\
\addlinespace
VMAF & Netflix perceptual quality model & Computed via FFmpeg with \texttt{libvmaf} on the reconstructed RGB frames against the source; reported as the clip-mean of per-frame VMAF scores. \\
\bottomrule
\end{tabular}
\caption{Evaluation metrics used for rate-distortion comparison.}
\label{tab:metrics}
\end{table*}

\section{Complete Rate-Distortion Curves}
\label{sec:all_rdcurves}
\begin{figure*}[t]\centering
  \providecommand{\rdPath}{figures/rd-graphs/}
\providecommand{\rdGutter}{0.2}
\providecommand{\rdSep}{0pt}
\providecommand{\rdLabelSep}{2pt}
\providecommand{\rdHead}[1]{\small #1}
\providecommand{\rdSubhead}[1]{\scriptsize\textcolor[gray]{0.35}{#1}}
\providecommand{\rdRowLabel}[1]{\rotatebox{90}{\small #1}}
\providecommand{\rdRateLabel}{\small BPP}
\makeatletter
\@ifundefined{rdW}{\newlength{\rdW}\newlength{\rdH}\newlength{\rdL}\newlength{\rdX}}{}
\makeatother
\setlength{\rdL}{0pt}
\settowidth{\rdX}{\rdRowLabel{PSNR (dB)}}\ifdim\rdX>\rdL\setlength{\rdL}{\rdX}\fi
\settowidth{\rdX}{\rdRowLabel{VMAF}}\ifdim\rdX>\rdL\setlength{\rdL}{\rdX}\fi
\settowidth{\rdX}{\rdRowLabel{MS-SSIM (dB)}}\ifdim\rdX>\rdL\setlength{\rdL}{\rdX}\fi
\settowidth{\rdX}{\rdRowLabel{SSIM (dB)}}\ifdim\rdX>\rdL\setlength{\rdL}{\rdX}\fi
\addtolength{\rdL}{\rdLabelSep}
\providecommand{\rdPanelWidth}{\dimexpr(\linewidth-\rdL-\rdSep*6-0.05pt)/4\relax}
\setlength{\rdW}{\rdPanelWidth}
\setlength{\rdH}{0.95\rdW}%
\setlength{\rdX}{\dimexpr\rdW-1.6851in\relax}\ifdim\rdX<0pt\setlength{\rdX}{-\rdX}\fi
\ifdim\rdX>2pt\message{^^JWARNING rd figure: panels drawn for 1.6851in but \noexpand\rdW is \the\rdW^^J}\fi
\begingroup
\setlength{\tabcolsep}{\rdSep}%
\renewcommand{\arraystretch}{1}%
\noindent\begin{tabular}{@{}r@{\hspace{\rdLabelSep}}cccc@{}}
& \hspace*{\rdGutter\rdW}\makebox[\dimexpr\rdW-\rdGutter\rdW\relax][c]{\rdHead{Bridge}} & \hspace*{\rdGutter\rdW}\makebox[\dimexpr\rdW-\rdGutter\rdW\relax][c]{\rdHead{MadRiver}} & \hspace*{\rdGutter\rdW}\makebox[\dimexpr\rdW-\rdGutter\rdW\relax][c]{\rdHead{Rane}} & \hspace*{\rdGutter\rdW}\makebox[\dimexpr\rdW-\rdGutter\rdW\relax][c]{\rdHead{Reef}} \\
& \hspace*{\rdGutter\rdW}\makebox[\dimexpr\rdW-\rdGutter\rdW\relax][c]{\rdSubhead{}} & \hspace*{\rdGutter\rdW}\makebox[\dimexpr\rdW-\rdGutter\rdW\relax][c]{\rdSubhead{}} & \hspace*{\rdGutter\rdW}\makebox[\dimexpr\rdW-\rdGutter\rdW\relax][c]{\rdSubhead{}} & \hspace*{\rdGutter\rdW}\makebox[\dimexpr\rdW-\rdGutter\rdW\relax][c]{\rdSubhead{}} \\
\raisebox{\dimexpr0.5\rdH-0.5\height\relax}{\rdRowLabel{PSNR (dB)}} & \includegraphics[width=\rdW]{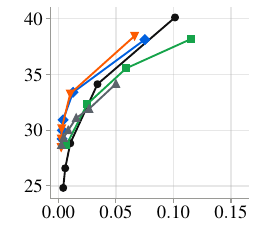} & \includegraphics[width=\rdW]{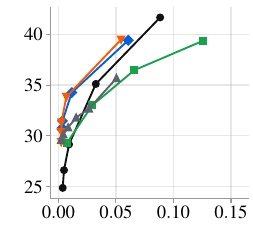} & \includegraphics[width=\rdW]{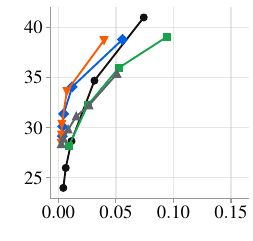} & \includegraphics[width=\rdW]{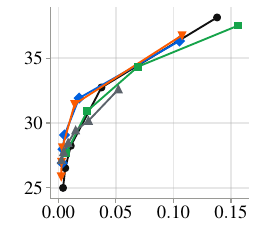} \\
\raisebox{\dimexpr0.5\rdH-0.5\height\relax}{\rdRowLabel{VMAF}} & \includegraphics[width=\rdW]{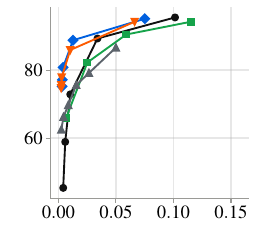} & \includegraphics[width=\rdW]{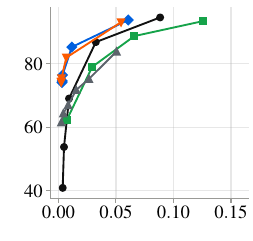} & \includegraphics[width=\rdW]{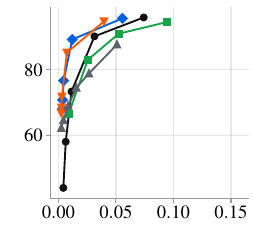} & \includegraphics[width=\rdW]{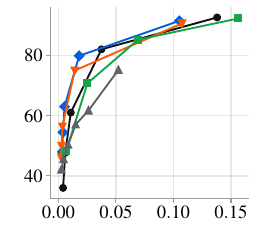} \\
\raisebox{\dimexpr0.5\rdH-0.5\height\relax}{\rdRowLabel{MS-SSIM (dB)}} & \includegraphics[width=\rdW]{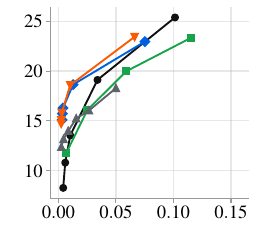} & \includegraphics[width=\rdW]{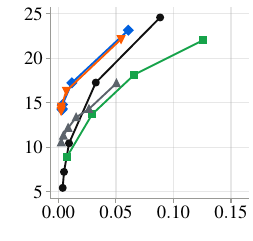} & \includegraphics[width=\rdW]{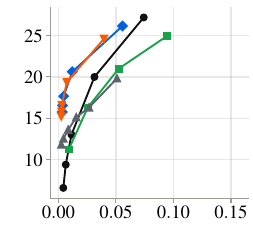} & \includegraphics[width=\rdW]{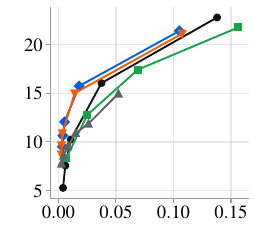} \\
\raisebox{\dimexpr0.5\rdH-0.5\height\relax}{\rdRowLabel{SSIM (dB)}} & \includegraphics[width=\rdW]{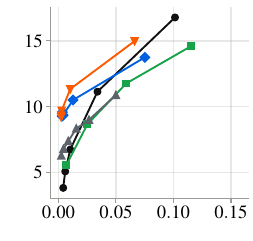} & \includegraphics[width=\rdW]{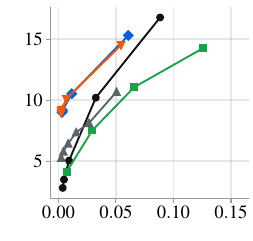} & \includegraphics[width=\rdW]{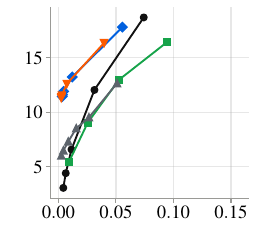} & \includegraphics[width=\rdW]{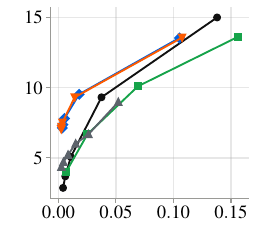} \\
\end{tabular}
\par\noindent\hspace*{\rdL}\makebox[\dimexpr\linewidth-\rdL\relax]{\rdRateLabel}
\par\vspace{1pt}\noindent\hspace*{\rdL}\includegraphics[width=\dimexpr\linewidth-\rdL\relax]{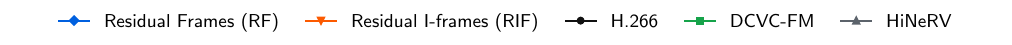}
\par\endgroup%

  \caption{\textbf{In-distribution} (\texttt{test\_within}) rate--distortion on all four scenes. Columns are scenes, rows are quality metrics.}
  \label{fig:rd_within}
\end{figure*}

Figure~\ref{fig:rd_within} contains complete rate--distortion curves for all the comparison methods on our four datasets and the four metrics on the \texttt{test\_within} set. The results across the datasets match the results from the main paper, with \chg{RIF and RF} above the H.266 anchor on all metrics over most of the rate range.

\begin{figure*}[t]\centering
  \providecommand{\rdPath}{figures/rd-graphs/}
\providecommand{\rdGutter}{0.2}
\providecommand{\rdSep}{0pt}
\providecommand{\rdLabelSep}{2pt}
\providecommand{\rdHead}[1]{\small #1}
\providecommand{\rdSubhead}[1]{\scriptsize\textcolor[gray]{0.35}{#1}}
\providecommand{\rdRowLabel}[1]{\rotatebox{90}{\small #1}}
\providecommand{\rdRateLabel}{\small BPP}
\makeatletter
\@ifundefined{rdW}{\newlength{\rdW}\newlength{\rdH}\newlength{\rdL}\newlength{\rdX}}{}
\makeatother
\setlength{\rdL}{0pt}
\settowidth{\rdX}{\rdRowLabel{PSNR (dB)}}\ifdim\rdX>\rdL\setlength{\rdL}{\rdX}\fi
\settowidth{\rdX}{\rdRowLabel{VMAF}}\ifdim\rdX>\rdL\setlength{\rdL}{\rdX}\fi
\settowidth{\rdX}{\rdRowLabel{MS-SSIM (dB)}}\ifdim\rdX>\rdL\setlength{\rdL}{\rdX}\fi
\settowidth{\rdX}{\rdRowLabel{SSIM (dB)}}\ifdim\rdX>\rdL\setlength{\rdL}{\rdX}\fi
\addtolength{\rdL}{\rdLabelSep}
\providecommand{\rdPanelWidth}{\dimexpr(\linewidth-\rdL-\rdSep*6-0.05pt)/4\relax}
\setlength{\rdW}{\rdPanelWidth}
\setlength{\rdH}{0.95\rdW}%
\setlength{\rdX}{\dimexpr\rdW-1.6851in\relax}\ifdim\rdX<0pt\setlength{\rdX}{-\rdX}\fi
\ifdim\rdX>2pt\message{^^JWARNING rd figure: panels drawn for 1.6851in but \noexpand\rdW is \the\rdW^^J}\fi
\begingroup
\setlength{\tabcolsep}{\rdSep}%
\renewcommand{\arraystretch}{1}%
\noindent\begin{tabular}{@{}r@{\hspace{\rdLabelSep}}cccc@{}}
& \hspace*{\rdGutter\rdW}\makebox[\dimexpr\rdW-\rdGutter\rdW\relax][c]{\rdHead{Bridge}} & \hspace*{\rdGutter\rdW}\makebox[\dimexpr\rdW-\rdGutter\rdW\relax][c]{\rdHead{MadRiver}} & \hspace*{\rdGutter\rdW}\makebox[\dimexpr\rdW-\rdGutter\rdW\relax][c]{\rdHead{Rane}} & \hspace*{\rdGutter\rdW}\makebox[\dimexpr\rdW-\rdGutter\rdW\relax][c]{\rdHead{Reef}} \\
& \hspace*{\rdGutter\rdW}\makebox[\dimexpr\rdW-\rdGutter\rdW\relax][c]{\rdSubhead{}} & \hspace*{\rdGutter\rdW}\makebox[\dimexpr\rdW-\rdGutter\rdW\relax][c]{\rdSubhead{}} & \hspace*{\rdGutter\rdW}\makebox[\dimexpr\rdW-\rdGutter\rdW\relax][c]{\rdSubhead{}} & \hspace*{\rdGutter\rdW}\makebox[\dimexpr\rdW-\rdGutter\rdW\relax][c]{\rdSubhead{}} \\
\raisebox{\dimexpr0.5\rdH-0.5\height\relax}{\rdRowLabel{PSNR (dB)}} & \includegraphics[width=\rdW]{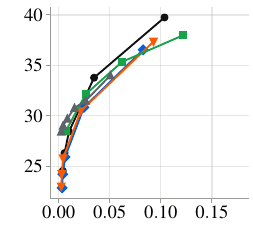} & \includegraphics[width=\rdW]{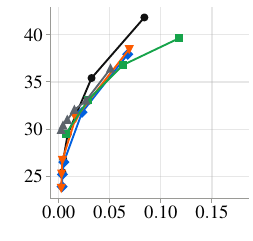} & \includegraphics[width=\rdW]{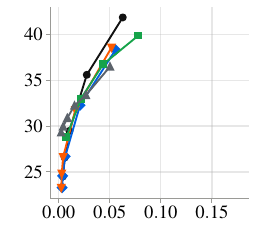} & \includegraphics[width=\rdW]{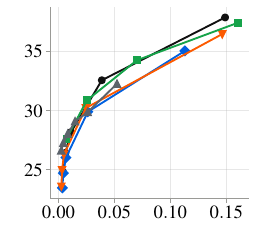} \\
\raisebox{\dimexpr0.5\rdH-0.5\height\relax}{\rdRowLabel{VMAF}} & \includegraphics[width=\rdW]{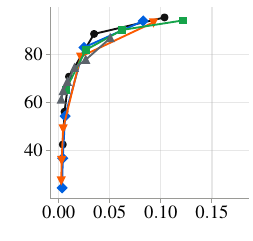} & \includegraphics[width=\rdW]{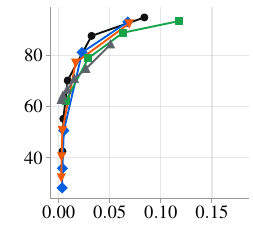} & \includegraphics[width=\rdW]{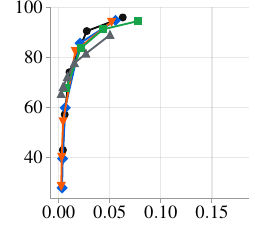} & \includegraphics[width=\rdW]{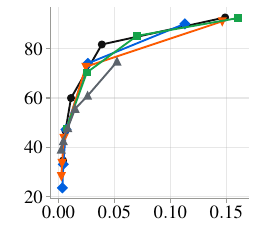} \\
\raisebox{\dimexpr0.5\rdH-0.5\height\relax}{\rdRowLabel{MS-SSIM (dB)}} & \includegraphics[width=\rdW]{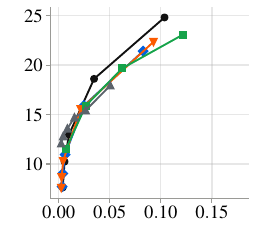} & \includegraphics[width=\rdW]{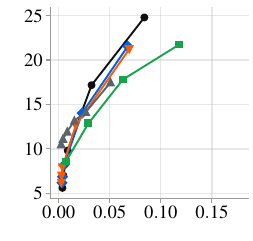} & \includegraphics[width=\rdW]{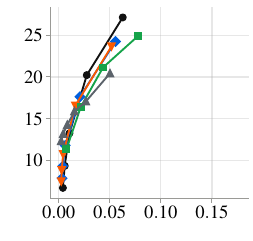} & \includegraphics[width=\rdW]{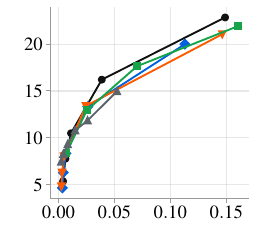} \\
\raisebox{\dimexpr0.5\rdH-0.5\height\relax}{\rdRowLabel{SSIM (dB)}} & \includegraphics[width=\rdW]{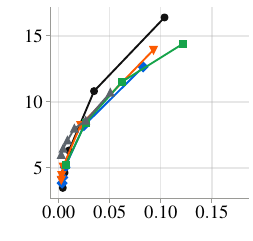} & \includegraphics[width=\rdW]{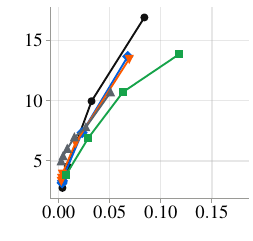} & \includegraphics[width=\rdW]{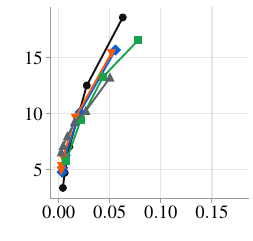} & \includegraphics[width=\rdW]{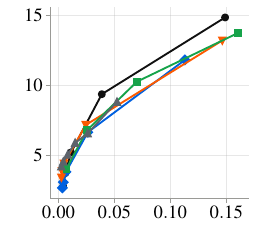} \\
\end{tabular}
\par\noindent\hspace*{\rdL}\makebox[\dimexpr\linewidth-\rdL\relax]{\rdRateLabel}
\par\vspace{1pt}\noindent\hspace*{\rdL}\includegraphics[width=\dimexpr\linewidth-\rdL\relax]{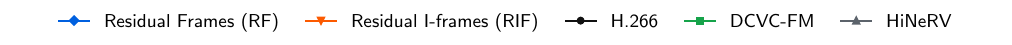}
\par\endgroup%

  \caption{\texttt{test\_after} rate--distortion on all four scenes. Columns are scenes, rows are quality metrics.}
  \label{fig:rd_after}
\end{figure*}

Figure~\ref{fig:rd_after} contains complete rate--distortion curves for all the comparison methods on our four datasets for all metrics on the \texttt{test\_after} set.

\begin{figure*}[t]\centering
  \providecommand{\rdPath}{figures/rd-graphs/}
\providecommand{\rdGutter}{0.2}
\providecommand{\rdSep}{0pt}
\providecommand{\rdLabelSep}{2pt}
\providecommand{\rdHead}[1]{\small #1}
\providecommand{\rdSubhead}[1]{\scriptsize\textcolor[gray]{0.35}{#1}}
\providecommand{\rdRowLabel}[1]{\rotatebox{90}{\small #1}}
\providecommand{\rdRateLabel}{\small BPP}
\makeatletter
\@ifundefined{rdW}{\newlength{\rdW}\newlength{\rdH}\newlength{\rdL}\newlength{\rdX}}{}
\makeatother
\setlength{\rdL}{0pt}
\settowidth{\rdX}{\rdRowLabel{PSNR (dB)}}\ifdim\rdX>\rdL\setlength{\rdL}{\rdX}\fi
\settowidth{\rdX}{\rdRowLabel{VMAF}}\ifdim\rdX>\rdL\setlength{\rdL}{\rdX}\fi
\settowidth{\rdX}{\rdRowLabel{MS-SSIM (dB)}}\ifdim\rdX>\rdL\setlength{\rdL}{\rdX}\fi
\settowidth{\rdX}{\rdRowLabel{SSIM (dB)}}\ifdim\rdX>\rdL\setlength{\rdL}{\rdX}\fi
\addtolength{\rdL}{\rdLabelSep}
\providecommand{\rdPanelWidth}{\dimexpr(\linewidth-\rdL-\rdSep*6-0.05pt)/4\relax}
\setlength{\rdW}{\rdPanelWidth}
\setlength{\rdH}{0.95\rdW}%
\setlength{\rdX}{\dimexpr\rdW-1.6851in\relax}\ifdim\rdX<0pt\setlength{\rdX}{-\rdX}\fi
\ifdim\rdX>2pt\message{^^JWARNING rd figure: panels drawn for 1.6851in but \noexpand\rdW is \the\rdW^^J}\fi
\begingroup
\setlength{\tabcolsep}{\rdSep}%
\renewcommand{\arraystretch}{1}%
\noindent\begin{tabular}{@{}r@{\hspace{\rdLabelSep}}cccc@{}}
& \hspace*{\rdGutter\rdW}\makebox[\dimexpr\rdW-\rdGutter\rdW\relax][c]{\rdHead{Bridge}} & \hspace*{\rdGutter\rdW}\makebox[\dimexpr\rdW-\rdGutter\rdW\relax][c]{\rdHead{MadRiver}} & \hspace*{\rdGutter\rdW}\makebox[\dimexpr\rdW-\rdGutter\rdW\relax][c]{\rdHead{Rane}} & \hspace*{\rdGutter\rdW}\makebox[\dimexpr\rdW-\rdGutter\rdW\relax][c]{\rdHead{Reef}} \\
& \hspace*{\rdGutter\rdW}\makebox[\dimexpr\rdW-\rdGutter\rdW\relax][c]{\rdSubhead{}} & \hspace*{\rdGutter\rdW}\makebox[\dimexpr\rdW-\rdGutter\rdW\relax][c]{\rdSubhead{}} & \hspace*{\rdGutter\rdW}\makebox[\dimexpr\rdW-\rdGutter\rdW\relax][c]{\rdSubhead{}} & \hspace*{\rdGutter\rdW}\makebox[\dimexpr\rdW-\rdGutter\rdW\relax][c]{\rdSubhead{}} \\
\raisebox{\dimexpr0.5\rdH-0.5\height\relax}{\rdRowLabel{PSNR (dB)}} & \includegraphics[width=\rdW]{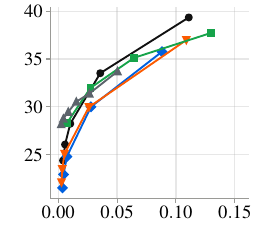} & \includegraphics[width=\rdW]{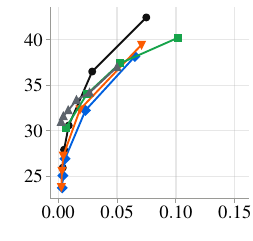} & \includegraphics[width=\rdW]{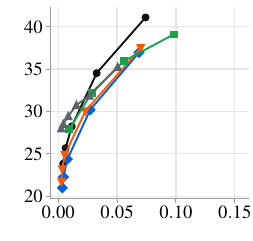} & \includegraphics[width=\rdW]{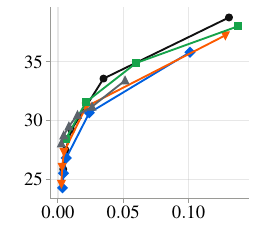} \\
\raisebox{\dimexpr0.5\rdH-0.5\height\relax}{\rdRowLabel{VMAF}} & \includegraphics[width=\rdW]{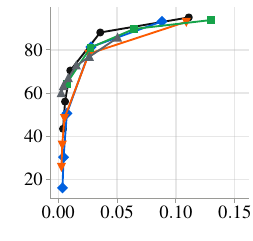} & \includegraphics[width=\rdW]{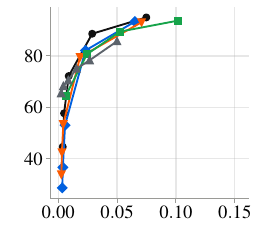} & \includegraphics[width=\rdW]{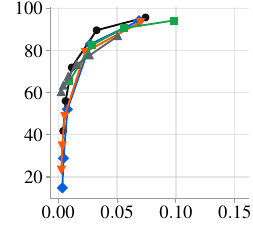} & \includegraphics[width=\rdW]{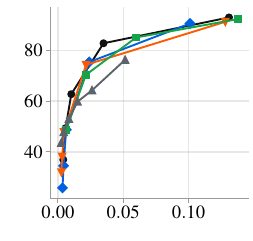} \\
\raisebox{\dimexpr0.5\rdH-0.5\height\relax}{\rdRowLabel{MS-SSIM (dB)}} & \includegraphics[width=\rdW]{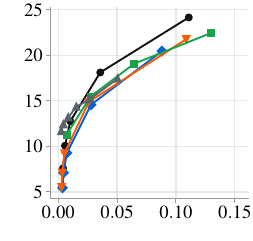} & \includegraphics[width=\rdW]{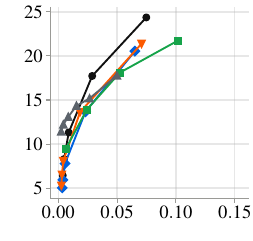} & \includegraphics[width=\rdW]{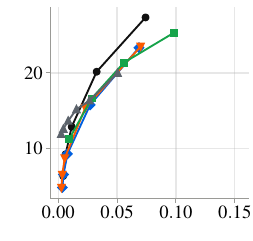} & \includegraphics[width=\rdW]{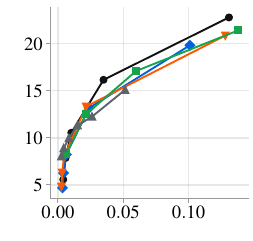} \\
\raisebox{\dimexpr0.5\rdH-0.5\height\relax}{\rdRowLabel{SSIM (dB)}} & \includegraphics[width=\rdW]{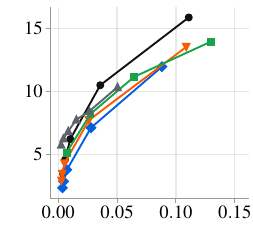} & \includegraphics[width=\rdW]{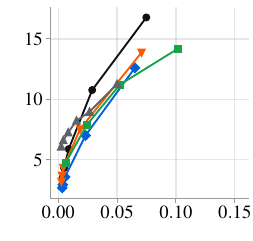} & \includegraphics[width=\rdW]{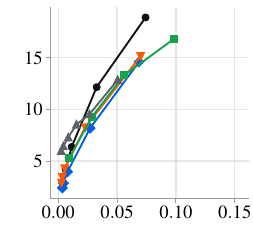} & \includegraphics[width=\rdW]{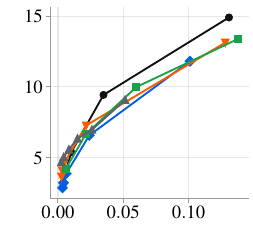} \\
\end{tabular}
\par\noindent\hspace*{\rdL}\makebox[\dimexpr\linewidth-\rdL\relax]{\rdRateLabel}
\par\vspace{1pt}\noindent\hspace*{\rdL}\includegraphics[width=\dimexpr\linewidth-\rdL\relax]{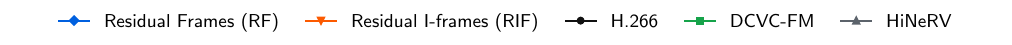}
\par\endgroup%

  \caption{\texttt{test\_dispersed} rate--distortion on all four scenes. Columns are scenes, rows are quality metrics.}
  \label{fig:rd_dispersed}
\end{figure*}

Figure~\ref{fig:rd_dispersed} contains complete rate--distortion curves for all the comparison methods on our four datasets for all metrics on the \texttt{test\_dispersed} set.

\section{Regarding Interpolation Methods for BD-Rate}

The original BD formulation used a cubic polynomial fit to the RD samples in the computation of BD-rate \cite{bjontegaard2001}. However, later work observed that cubic interpolation can be unstable for some RD-curve constellations \cite{bjontegaard2008,herglotz2024}. While the results in Table 2 of the main paper used cubic interpolation without incident, we found that for some dataset/metric pairs, the RD curve points with the highest QP for the \chg{RF and RIF methods} triggered an unstable regime in the cubic interpolation and yielded BD-rate values that did not reflect the method's performance. Inspection of the RD curves suggests that the discrepancy arises from the interpolant rather than from a reversal in the rate-distortion point measurements.  

This behavior is driven by a subset of clips where the highest QP values (52, 47, 42) yield nearly identical (or identical) results due to the high level of quantization. In this case, the three RD curve points corresponding to these QPs end up coincident or very close together; the cubic fit is unstable and thus the per-clip BD-rates calculated for these clips yield very large numbers, which dominate the arithmetic mean BD-rate reported in the results tables. This effect is most pronounced on MadRiver and Rane when computing BD-rate with the SSIM and MS-SSIM metrics.

Shape-preserving Piecewise Cubic Hermite Interpolation (PCHIP) \cite{fritschcarlson1980} is a widely used and more robust alternative in codec evaluation workflows \cite{pateuxjung2007, barmanetal2022}. In particular, PCHIP is generally more robust when RD points are closely clustered and exhibit only weak local curvature, because its local, shape-preserving construction keeps the interpolant close to the underlying trend without introducing spurious oscillation or overshoot \cite{fritschcarlson1980,fritschbutland1984,barmanetal2022}.

To be as transparent as possible about our method's performance, we include two complete sets of results tables, analogous to Table 2 from the main paper: one set reports BD-rate computed using cubic interpolation (as in Table 2), and the other uses PCHIP. Note that the results from the main paper Table 2 hold well when PCHIP is used: the performance for the four datasets on \texttt{test\_within} remains substantially ahead of all other methods, with an average BD-rate improvement of \chg{59.9\% for RIF (and 51.0\% for RF)}. Furthermore, the same trend appears across all metrics and datasets when using PCHIP: both RIF and RF outperform all other methods on \texttt{test\_within}, and RIF performs best in every case except VMAF on Bridge and Reef, where RF is slightly ahead.

\section{Complete BD-Rate Results}

Tables \ref{tab:t1a_main_results_(psnr)_pchip}--\ref{tab:t1d_main_results_(ssim)_pchip} give BD-rate results analogous to the main paper Table 2, with BD-rates computed using PCHIP rather than cubic interpolation. Each table provides BD-rates with respect to one of the four metrics (PSNR, VMAF, MS-SSIM, SSIM). Tables \ref{tab:t1a_main_results_(psnr)_cubic}--\ref{tab:t1d_main_results_(ssim)_cubic} give corresponding results, but with BD-rates computed using cubic interpolation. The rate-distortion curves described in Section \ref{sec:all_rdcurves} and the results from the corresponding tables using PCHIP indicate that the outliers (e.g., BD-rate of $+1.5 \times 10^5\%$ for RF on \texttt{test\_within} for MadRiver \chg{with MS-SSIM, or $+3.7 \times 10^{13}\%$ for RIF on \texttt{test\_within} for MadRiver with SSIM}) are indicative of instability from the cubic BD-rate interpolation rather than poor performance of the \chg{RF and RIF methods}.

\chg{The DCVC-UF rows appear only in Table~\ref{tab:t1c_main_results_(ms-ssim)_pchip} and Table~\ref{tab:t1a_main_results_(psnr)_cubic}; Section~\ref{sec:uf} describes how they were produced.}

\begin{table*}[!t]
\centering
\small
\caption{BD-rate (\%) computed on PSNR against the H.266 anchor, per scene and per split, using a monotone piecewise-cubic (PCHIP) fit.}
\label{tab:t1a_main_results_(psnr)_pchip}
\begin{tabular}{lrrr!{\color{rulegray}\vrule}rrr!{\color{rulegray}\vrule}rrr!{\color{rulegray}\vrule}rrr}
\toprule
Method & \multicolumn{3}{c}{Bridge} & \multicolumn{3}{c}{MadRiver} & \multicolumn{3}{c}{Rane} & \multicolumn{3}{c}{Reef} \\
\cmidrule(lr){2-4} \cmidrule(lr){5-7} \cmidrule(lr){8-10} \cmidrule(lr){11-13}
 & within & after & \multicolumn{1}{r}{disp.} & within & after & \multicolumn{1}{r}{disp.} & within & after & \multicolumn{1}{r}{disp.} & within & after & disp. \\
\midrule
H.266 & 0.0 & 0.0 & 0.0 & 0.0 & \textbf{0.0} & \textbf{0.0} & 0.0 & 0.0 & 0.0 & 0.0 & \textbf{0.0} & \textbf{0.0} \\
DCVC-FM & +9.6 & +11.6 & +8.8 & +11.6 & +12.0 & +8.5 & +13.8 & +14.0 & +17.5 & +5.5 & \chg{+2.8} & \chg{+2.1} \\
HiNeRV & -13.1 & \textbf{-11.9} & \textbf{-14.2} & +1.3 & +8.7 & +9.3 & -6.6 & \textbf{-2.8} & \textbf{-7.7} & +2.8 & +5.4 & +4.5 \\
Residual Frames (RF) & -52.7 & +32.5 & +71.8 & -54.2 & +37.1 & +68.0 & -57.5 & +19.9 & +63.8 & -39.5 & +45.8 & +63.6 \\
Residual I-frames (RIF) & \textbf{-61.4} & +18.6 & +50.3 & \textbf{-64.0} & +14.3 & +34.4 & \textbf{-69.2} & -2.0 & +36.5 & \textbf{-44.9} & +15.2 & +18.5 \\
\bottomrule
\end{tabular}
\end{table*}
\begin{table*}[!t]
\centering
\small
\caption{BD-rate (\%) computed on VMAF against the H.266 anchor, per scene and per split, using a monotone piecewise-cubic (PCHIP) fit.}
\label{tab:t1b_main_results_(vmaf)_pchip}
\begin{tabular}{lrrr!{\color{rulegray}\vrule}rrr!{\color{rulegray}\vrule}rrr!{\color{rulegray}\vrule}rrr}
\toprule
Method & \multicolumn{3}{c}{Bridge} & \multicolumn{3}{c}{MadRiver} & \multicolumn{3}{c}{Rane} & \multicolumn{3}{c}{Reef} \\
\cmidrule(lr){2-4} \cmidrule(lr){5-7} \cmidrule(lr){8-10} \cmidrule(lr){11-13}
 & within & after & \multicolumn{1}{r}{disp.} & within & after & \multicolumn{1}{r}{disp.} & within & after & \multicolumn{1}{r}{disp.} & within & after & disp. \\
\midrule
H.266 & 0.0 & \textbf{0.0} & \textbf{0.0} & 0.0 & \textbf{0.0} & \textbf{0.0} & 0.0 & 0.0 & \textbf{0.0} & 0.0 & \textbf{0.0} & \textbf{0.0} \\
DCVC-FM & +24.9 & +24.5 & +27.4 & +26.4 & +30.2 & +19.2 & +18.4 & +14.4 & +25.2 & +24.0 & \chg{+21.3} & \chg{+20.6} \\
HiNeRV & +15.1 & +15.5 & +21.4 & +33.0 & +57.2 & +35.0 & +18.5 & +13.8 & +16.2 & +67.9 & +62.7 & +62.9 \\
Residual Frames (RF) & \textbf{-64.5} & +17.1 & +45.0 & -60.8 & +26.2 & +37.2 & -59.9 & +5.1 & +38.3 & \textbf{-45.1} & +13.3 & +20.6 \\
Residual I-frames (RIF) & -63.0 & +14.5 & +42.2 & \textbf{-62.6} & +7.8 & +17.5 & \textbf{-64.6} & \textbf{-8.1} & +27.2 & -42.8 & +6.2 & +5.7 \\
\bottomrule
\end{tabular}
\end{table*}
\begin{table*}[!t]
\centering
\small
\caption{BD-rate (\%) computed on MS-SSIM against the H.266 anchor, per scene and per split, using a monotone piecewise-cubic (PCHIP) fit.}
\label{tab:t1c_main_results_(ms-ssim)_pchip}
\begin{tabular}{lrrr!{\color{rulegray}\vrule}rrr!{\color{rulegray}\vrule}rrr!{\color{rulegray}\vrule}rrr}
\toprule
Method & \multicolumn{3}{c}{Bridge} & \multicolumn{3}{c}{MadRiver} & \multicolumn{3}{c}{Rane} & \multicolumn{3}{c}{Reef} \\
\cmidrule(lr){2-4} \cmidrule(lr){5-7} \cmidrule(lr){8-10} \cmidrule(lr){11-13}
 & within & after & \multicolumn{1}{r}{disp.} & within & after & \multicolumn{1}{r}{disp.} & within & after & \multicolumn{1}{r}{disp.} & within & after & disp. \\
\midrule
H.266 & 0.0 & \textbf{0.0} & \textbf{0.0} & 0.0 & \textbf{0.0} & \textbf{0.0} & 0.0 & 0.0 & \textbf{0.0} & 0.0 & \chg{0.0} & \textbf{0.0} \\
DCVC-FM & +34.4 & +33.7 & +34.7 & +32.9 & +38.3 & +28.1 & +26.7 & +24.9 & +30.4 & +24.7 & \chg{+24.1} & \chg{+23.8} \\
\chg{DCVC-UF} & \chg{+27.2} & \chg{+26.2} & \chg{+28.9} & \chg{+37.5} & \chg{+39.5} & \chg{+33.9} & \chg{+40.5} & \chg{+39.3} & \chg{+44.8} & \chg{+9.9} & \chg{+7.0} & \chg{+7.9} \\
\chg{DCVC-UF (fine-tuned)} & \chg{+28.2} & \chg{+29.2} & \chg{+33.2} & \chg{+34.1} & \chg{+36.9} & \chg{+33.7} & \chg{+35.8} & \chg{+38.9} & \chg{+44.3} & \chg{-1.4} & \chg{\textbf{-2.2}} & \chg{+1.9} \\
HiNeRV & +1.6 & +4.6 & +3.1 & -0.1 & +5.3 & +4.0 & +3.8 & +3.3 & +0.7 & +25.6 & +27.6 & +25.9 \\
Residual Frames (RF) & -53.4 & +15.8 & +64.3 & -54.6 & +10.1 & +57.0 & -63.0 & -4.6 & +43.3 & -48.2 & +21.6 & +32.0 \\
Residual I-frames (RIF) & \textbf{-64.2} & +4.6 & +35.5 & \textbf{-61.0} & +5.1 & +24.1 & \textbf{-70.6} & \textbf{-14.1} & +25.4 & \textbf{-51.5} & +8.5 & +12.5 \\
\bottomrule
\end{tabular}
\end{table*}
\begin{table*}[!t]
\centering
\small
\caption{BD-rate (\%) computed on SSIM against the H.266 anchor, per scene and per split, using a monotone piecewise-cubic (PCHIP) fit.}
\label{tab:t1d_main_results_(ssim)_pchip}
\begin{tabular}{lrrr!{\color{rulegray}\vrule}rrr!{\color{rulegray}\vrule}rrr!{\color{rulegray}\vrule}rrr}
\toprule
Method & \multicolumn{3}{c}{Bridge} & \multicolumn{3}{c}{MadRiver} & \multicolumn{3}{c}{Rane} & \multicolumn{3}{c}{Reef} \\
\cmidrule(lr){2-4} \cmidrule(lr){5-7} \cmidrule(lr){8-10} \cmidrule(lr){11-13}
 & within & after & \multicolumn{1}{r}{disp.} & within & after & \multicolumn{1}{r}{disp.} & within & after & \multicolumn{1}{r}{disp.} & within & after & disp. \\
\midrule
H.266 & 0.0 & 0.0 & 0.0 & 0.0 & \textbf{0.0} & \textbf{0.0} & 0.0 & 0.0 & 0.0 & 0.0 & \textbf{0.0} & \textbf{0.0} \\
DCVC-FM & +37.7 & +39.9 & +40.5 & +34.1 & +37.7 & +29.3 & +28.1 & +26.0 & +30.9 & +34.3 & \chg{+30.5} & \chg{+30.2} \\
HiNeRV & -5.1 & \textbf{-3.6} & \textbf{-5.1} & -4.3 & +0.7 & +0.4 & -1.4 & +2.7 & \textbf{-4.9} & +13.7 & +18.6 & +17.4 \\
Residual Frames (RF) & -50.5 & +36.1 & +102.1 & -51.6 & +21.9 & +100.1 & -54.1 & +4.0 & +60.8 & -47.3 & +59.5 & +88.5 \\
Residual I-frames (RIF) & \textbf{-64.2} & +12.9 & +46.0 & \textbf{-60.1} & +11.1 & +30.1 & \textbf{-67.0} & \textbf{-10.0} & +28.9 & \textbf{-52.7} & +22.0 & +26.8 \\
\bottomrule
\end{tabular}
\end{table*}

\begin{table*}[!t]
\centering
\small
\caption{BD-rate (\%) computed on PSNR against the H.266 anchor, per scene and per split, using a cubic-polynomial fit.}
\label{tab:t1a_main_results_(psnr)_cubic}
\begin{tabular}{lrrr!{\color{rulegray}\vrule}rrr!{\color{rulegray}\vrule}rrr!{\color{rulegray}\vrule}rrr}
\toprule
Method & \multicolumn{3}{c}{Bridge} & \multicolumn{3}{c}{MadRiver} & \multicolumn{3}{c}{Rane} & \multicolumn{3}{c}{Reef} \\
\cmidrule(lr){2-4} \cmidrule(lr){5-7} \cmidrule(lr){8-10} \cmidrule(lr){11-13}
 & within & after & \multicolumn{1}{r}{disp.} & within & after & \multicolumn{1}{r}{disp.} & within & after & \multicolumn{1}{r}{disp.} & within & after & disp. \\
\midrule
H.266 & 0.0 & 0.0 & 0.0 & 0.0 & \textbf{0.0} & \textbf{0.0} & 0.0 & 0.0 & 0.0 & 0.0 & \chg{0.0} & \chg{0.0} \\
DCVC-FM & +9.8 & +11.9 & +9.2 & +12.0 & +12.5 & +9.5 & +14.4 & +14.6 & +18.5 & +5.8 & \chg{+2.5} & \chg{+2.1} \\
\chg{DCVC-UF} & \chg{+21.0} & \chg{+21.9} & \chg{+20.2} & \chg{+32.9} & \chg{+34.2} & \chg{+31.2} & \chg{+41.6} & \chg{+42.1} & \chg{+46.7} & \chg{+4.4} & \chg{-1.2} & \chg{-0.6} \\
\chg{DCVC-UF (fine-tuned)} & \chg{+1.2} & \chg{+3.9} & \chg{+4.4} & \chg{+5.6} & \chg{+6.9} & \chg{+10.0} & \chg{+25.0} & \chg{+29.2} & \chg{+36.6} & \chg{-17.7} & \chg{\textbf{-19.4}} & \chg{\textbf{-16.9}} \\
HiNeRV & -11.7 & \textbf{-9.7} & \textbf{-13.9} & +3.7 & +5.0 & +11.5 & -8.0 & \textbf{-2.8} & \textbf{-8.8} & +5.3 & +5.8 & +6.8 \\
Residual Frames (RF) & -47.7 & +34.6 & +73.5 & -45.3 & +39.9 & +70.2 & -55.7 & +20.5 & +64.3 & -37.3 & +49.9 & +68.7 \\
Residual I-frames (RIF) & \textbf{-58.0} & +27.5 & +59.6 & \textbf{-55.1} & +30.3 & +46.5 & \textbf{-68.0} & +1.6 & +42.6 & \textbf{-41.8} & +23.3 & +27.0 \\
\bottomrule
\end{tabular}
\end{table*}
\begin{table*}[!t]
\centering
\small
\caption{BD-rate (\%) computed on VMAF against the H.266 anchor, per scene and per split, using a cubic-polynomial fit.}
\label{tab:t1b_main_results_(vmaf)_cubic}
\begin{tabular}{lrrr!{\color{rulegray}\vrule}rrr!{\color{rulegray}\vrule}rrr!{\color{rulegray}\vrule}rrr}
\toprule
Method & \multicolumn{3}{c}{Bridge} & \multicolumn{3}{c}{MadRiver} & \multicolumn{3}{c}{Rane} & \multicolumn{3}{c}{Reef} \\
\cmidrule(lr){2-4} \cmidrule(lr){5-7} \cmidrule(lr){8-10} \cmidrule(lr){11-13}
 & within & after & \multicolumn{1}{r}{disp.} & within & after & \multicolumn{1}{r}{disp.} & within & after & \multicolumn{1}{r}{disp.} & within & after & disp. \\
\midrule
H.266 & 0.0 & \textbf{0.0} & \textbf{0.0} & 0.0 & \textbf{0.0} & \textbf{0.0} & 0.0 & 0.0 & \textbf{0.0} & 0.0 & \textbf{0.0} & \textbf{0.0} \\
DCVC-FM & +36.5 & +35.4 & +38.9 & +34.1 & +37.7 & +28.8 & +29.2 & +25.6 & +37.4 & +30.9 & \chg{+28.4} & \chg{+26.1} \\
HiNeRV & +18.8 & +19.3 & +25.6 & +35.3 & +62.3 & +37.9 & +22.4 & +15.5 & +20.2 & +69.0 & +62.2 & +63.5 \\
Residual Frames (RF) & \textbf{-64.9} & +13.5 & +40.5 & \textbf{-59.2} & +22.3 & +32.5 & -60.6 & +2.1 & +33.9 & \textbf{-44.7} & +12.7 & +18.9 \\
Residual I-frames (RIF) & -62.5 & +11.0 & +37.5 & -54.2 & +5.2 & +13.2 & \textbf{-65.0} & \textbf{-11.5} & +23.0 & -42.3 & +5.1 & +4.0 \\
\bottomrule
\end{tabular}
\end{table*}
\begin{table*}[!t]
\centering
\small
\caption{BD-rate (\%) computed on MS-SSIM against the H.266 anchor, per scene and per split, using a cubic-polynomial fit.}
\label{tab:t1c_main_results_(ms-ssim)_cubic}
\begin{tabular}{lrrr!{\color{rulegray}\vrule}rrr!{\color{rulegray}\vrule}rrr!{\color{rulegray}\vrule}rrr}
\toprule
Method & \multicolumn{3}{c}{Bridge} & \multicolumn{3}{c}{MadRiver} & \multicolumn{3}{c}{Rane} & \multicolumn{3}{c}{Reef} \\
\cmidrule(lr){2-4} \cmidrule(lr){5-7} \cmidrule(lr){8-10} \cmidrule(lr){11-13}
 & within & after & \multicolumn{1}{r}{disp.} & within & after & \multicolumn{1}{r}{disp.} & within & after & \multicolumn{1}{r}{disp.} & within & after & disp. \\
\midrule
H.266 & 0.0 & \textbf{0.0} & \textbf{0.0} & \textbf{0.0} & \textbf{0.0} & \textbf{0.0} & 0.0 & 0.0 & \textbf{0.0} & 0.0 & \textbf{0.0} & \textbf{0.0} \\
DCVC-FM & +33.8 & +32.9 & +33.6 & +32.8 & +39.9 & +28.8 & +26.8 & +25.1 & +30.8 & +24.2 & \chg{+23.5} & \chg{+23.3} \\
HiNeRV & +3.6 & +8.2 & +4.7 & +2.1 & +7.2 & +5.6 & +3.3 & +3.8 & +1.8 & +25.9 & +26.5 & +26.1 \\
Residual Frames (RF) & +14.8 & +17.3 & +66.7 & +1.5e+05 & +14.2 & +60.0 & -61.0 & -3.6 & +45.0 & -46.6 & +24.8 & +35.6 \\
Residual I-frames (RIF) & \textbf{-60.9} & +8.0 & +39.0 & +37.0 & +16.6 & +30.1 & \textbf{-68.6} & \textbf{-12.2} & +27.9 & \textbf{-49.6} & +12.7 & +17.1 \\
\bottomrule
\end{tabular}
\end{table*}
\begin{table*}[!t]
\centering
\small
\caption{BD-rate (\%) computed on SSIM against the H.266 anchor, per scene and per split, using a cubic-polynomial fit.}
\label{tab:t1d_main_results_(ssim)_cubic}
\begin{tabular}{lrrr!{\color{rulegray}\vrule}rrr!{\color{rulegray}\vrule}rrr!{\color{rulegray}\vrule}rrr}
\toprule
Method & \multicolumn{3}{c}{Bridge} & \multicolumn{3}{c}{MadRiver} & \multicolumn{3}{c}{Rane} & \multicolumn{3}{c}{Reef} \\
\cmidrule(lr){2-4} \cmidrule(lr){5-7} \cmidrule(lr){8-10} \cmidrule(lr){11-13}
 & within & after & \multicolumn{1}{r}{disp.} & within & after & \multicolumn{1}{r}{disp.} & within & after & \multicolumn{1}{r}{disp.} & within & after & disp. \\
\midrule
H.266 & 0.0 & 0.0 & 0.0 & 0.0 & 0.0 & 0.0 & 0.0 & 0.0 & 0.0 & 0.0 & \textbf{0.0} & \textbf{0.0} \\
DCVC-FM & +37.8 & +40.2 & +40.6 & +37.0 & +41.2 & +31.1 & +29.1 & +26.5 & +32.2 & +35.7 & \chg{+31.2} & \chg{+31.0} \\
HiNeRV & -4.1 & \textbf{-2.4} & \textbf{-5.1} & \textbf{-7.9} & \textbf{-2.7} & \textbf{-1.5} & -4.1 & +1.7 & \textbf{-7.1} & +10.1 & +14.2 & +15.1 \\
 RF & -30.0 & +37.1 & +105.3 & +1.3e+78 & +17.7 & +96.5 & +1.5e+18 & +2.4 & +53.3 & -40.6 & +64.0 & +93.3 \\
RIF & \textbf{-67.3} & +10.9 & +46.2 & +3.7e+13 & +4.0 & +28.8 & \textbf{-69.4} & \textbf{-12.2} & +25.9 & \textbf{-46.3} & +2.3e+05 & +43.2 \\
\bottomrule
\end{tabular}
\end{table*}
\clearpage

\clearpage

\clearpage

\clearpage

\section{Temporal Generalization}
\label{sec:horizon}

\begin{figure*}[t]\centering
  \includegraphics[width=\linewidth]{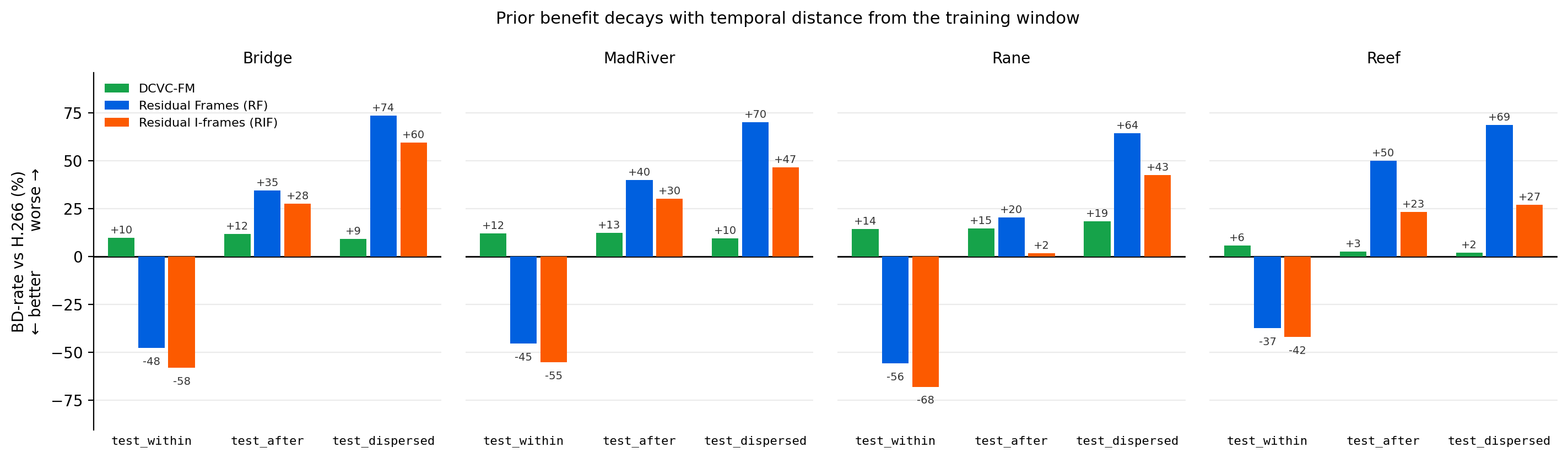}
  \caption{\chg{PSNR BD-rate (\%) against the H.266 anchor on each evaluation split, ordered by distance from the training window. Negative is better. The values match Table 2 of the main paper.}}
  \label{fig:horizon}
\end{figure*}

\begin{figure*}[t]\centering
  \includegraphics[width=\linewidth]{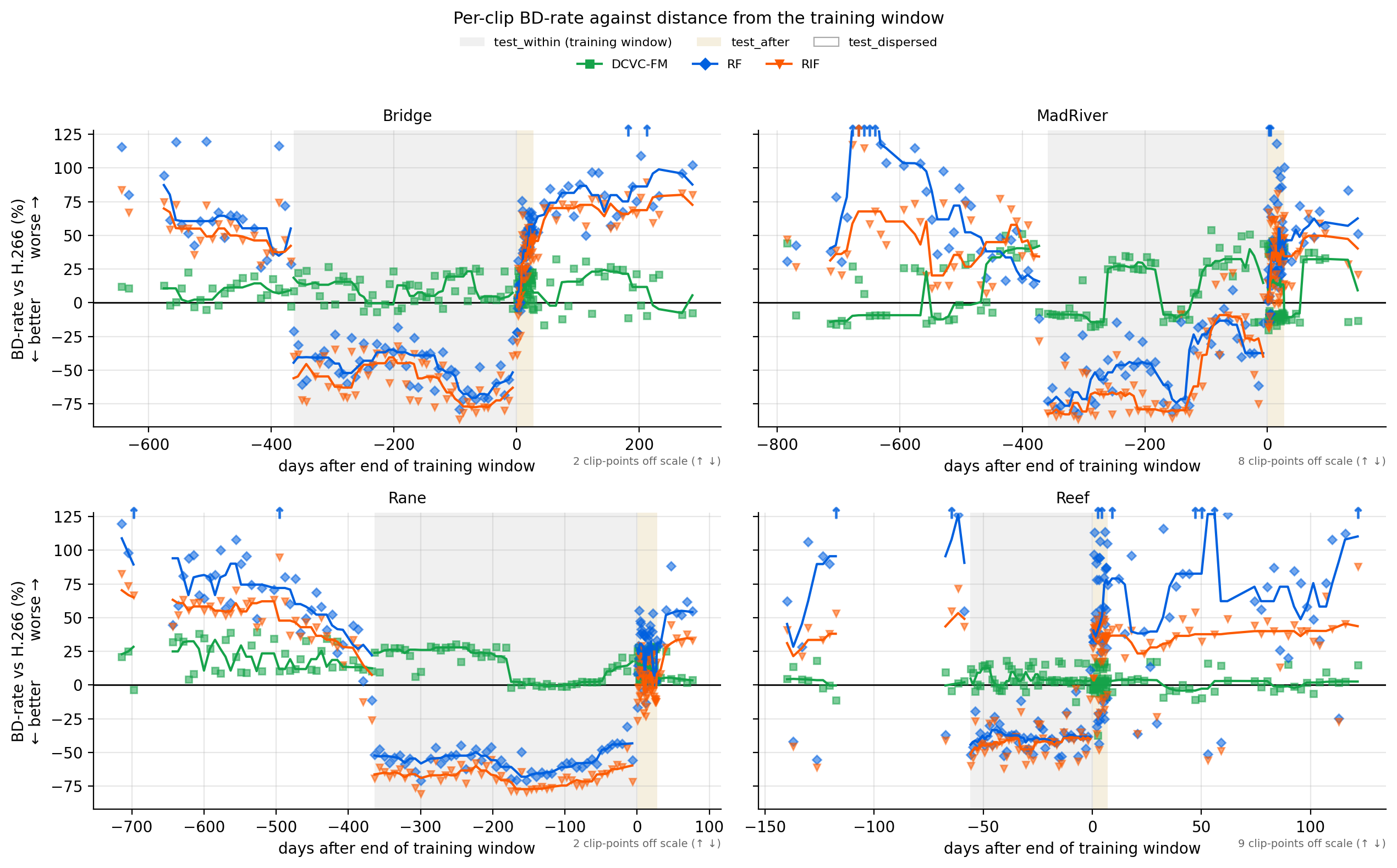}
  \caption{\chg{Per-clip PSNR BD-rate (\%) against the H.266 anchor, plotted against each clip's distance in days from the end of the training window. Markers are individual clips and lines are running medians. The gray band is the training window (\texttt{test\_within}), the tan band is \texttt{test\_after}, and all other clips are \texttt{test\_dispersed}. Negative is better; arrows mark clips beyond the plotted range.}}
  \label{fig:horizon_time}
\end{figure*}

\chg{Section 5 of the main paper notes that RF and RIF lose their advantage outside the training window. Figures~\ref{fig:horizon} and~\ref{fig:horizon_time} show this in more detail.}

\chg{Figure~\ref{fig:horizon} plots the PSNR BD-rate against the H.266 anchor for each evaluation split; the values are the same as in Table 2 of the main paper. On all four scenes, RF and RIF go from well below the anchor on \texttt{test\_within} to above it on \texttt{test\_after}, and further above it on \texttt{test\_dispersed}. DCVC-FM, which is not trained on any of our scenes, changes much less across the three splits.}

\chg{Figure~\ref{fig:horizon_time} drops the split boundaries and places every evaluation clip at its distance in days from the end of the training window. RF and RIF stay ahead of the anchor across the training window and lose most of that advantage within the first few weeks after it closes. Clips recorded before the training window also lose to the anchor, so the penalty follows distance from the training window rather than direction in time. This is consistent with the prior memorizing the scene's appearance during the training timespan, and supports the periodic model updates discussed in the main paper as a way to keep its predictions current.}

\clearpage

\section{Fine-Tuning a Learned Codec on Each Scene}
\label{sec:uf}

\chg{A natural alternative to a timestamp-conditioned prior is to take a strong learned video codec and specialize it to one camera. We test this with DCVC-UF~\cite{li2026ultra}, starting from its released HT-S checkpoint. For each scene, we fine-tune the inter-frame model for 12 epochs on about 2,000 clips of 129 consecutive frames drawn from the training-window videos, excluding the stretches used for \texttt{test\_within}. The intra-frame model stays frozen, as in DCVC-UF's own video training. Clips are 256$\times$256, the same resolution as our evaluation clips, and each fine-tuning run takes about 7 hours on one RTX 2080 Ti. We evaluate the pretrained and fine-tuned models on all three splits with intra period 32, as for the other methods. DCVC-UF results are reported for PSNR and MS-SSIM only.}

\begin{figure*}[t]\centering
  \providecommand{\rdPath}{figures/rd-graphs/}
\providecommand{\rdGutter}{0.2}
\providecommand{\rdSep}{0pt}
\providecommand{\rdLabelSep}{2pt}
\providecommand{\rdHead}[1]{\small #1}
\providecommand{\rdSubhead}[1]{\scriptsize\textcolor[gray]{0.35}{#1}}
\providecommand{\rdRowLabel}[1]{\rotatebox{90}{\small #1}}
\providecommand{\rdRateLabel}{\small BPP}
\makeatletter
\@ifundefined{rdW}{\newlength{\rdW}\newlength{\rdH}\newlength{\rdL}\newlength{\rdX}}{}
\makeatother
\setlength{\rdL}{0pt}
\settowidth{\rdX}{\rdRowLabel{\texttt{test\_within}}}\ifdim\rdX>\rdL\setlength{\rdL}{\rdX}\fi
\settowidth{\rdX}{\rdRowLabel{\texttt{test\_after}}}\ifdim\rdX>\rdL\setlength{\rdL}{\rdX}\fi
\settowidth{\rdX}{\rdRowLabel{\texttt{test\_dispersed}}}\ifdim\rdX>\rdL\setlength{\rdL}{\rdX}\fi
\addtolength{\rdL}{\rdLabelSep}
\providecommand{\rdPanelWidth}{\dimexpr(\linewidth-\rdL-\rdSep*6-0.05pt)/4\relax}
\setlength{\rdW}{\rdPanelWidth}
\setlength{\rdH}{0.95\rdW}%
\setlength{\rdX}{\dimexpr\rdW-1.6851in\relax}\ifdim\rdX<0pt\setlength{\rdX}{-\rdX}\fi
\ifdim\rdX>2pt\message{^^JWARNING rd figure: panels drawn for 1.6851in but \noexpand\rdW is \the\rdW^^J}\fi
\begingroup
\setlength{\tabcolsep}{\rdSep}%
\renewcommand{\arraystretch}{1}%
\noindent\begin{tabular}{@{}r@{\hspace{\rdLabelSep}}cccc@{}}
& \hspace*{\rdGutter\rdW}\makebox[\dimexpr\rdW-\rdGutter\rdW\relax][c]{\rdHead{Bridge}} & \hspace*{\rdGutter\rdW}\makebox[\dimexpr\rdW-\rdGutter\rdW\relax][c]{\rdHead{MadRiver}} & \hspace*{\rdGutter\rdW}\makebox[\dimexpr\rdW-\rdGutter\rdW\relax][c]{\rdHead{Rane}} & \hspace*{\rdGutter\rdW}\makebox[\dimexpr\rdW-\rdGutter\rdW\relax][c]{\rdHead{Reef}} \\
& \hspace*{\rdGutter\rdW}\makebox[\dimexpr\rdW-\rdGutter\rdW\relax][c]{\rdSubhead{}} & \hspace*{\rdGutter\rdW}\makebox[\dimexpr\rdW-\rdGutter\rdW\relax][c]{\rdSubhead{}} & \hspace*{\rdGutter\rdW}\makebox[\dimexpr\rdW-\rdGutter\rdW\relax][c]{\rdSubhead{}} & \hspace*{\rdGutter\rdW}\makebox[\dimexpr\rdW-\rdGutter\rdW\relax][c]{\rdSubhead{}} \\
\raisebox{\dimexpr0.5\rdH-0.5\height\relax}{\rdRowLabel{\texttt{test\_within}}} & \includegraphics[width=\rdW]{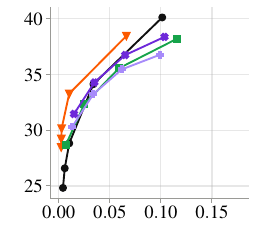} & \includegraphics[width=\rdW]{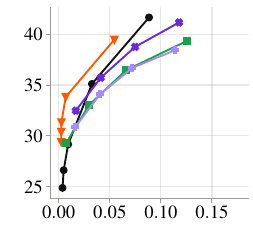} & \includegraphics[width=\rdW]{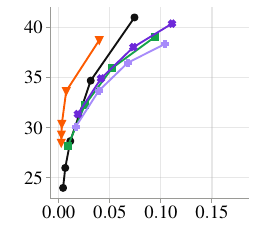} & \includegraphics[width=\rdW]{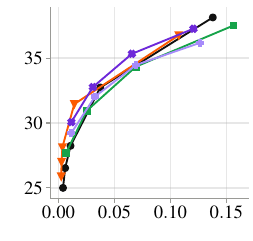} \\
\raisebox{\dimexpr0.5\rdH-0.5\height\relax}{\rdRowLabel{\texttt{test\_after}}} & \includegraphics[width=\rdW]{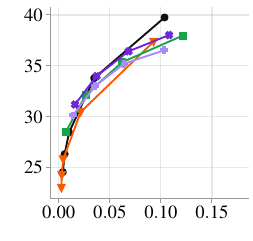} & \includegraphics[width=\rdW]{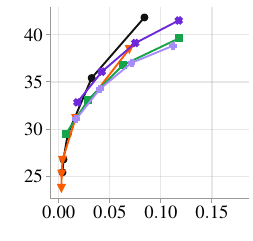} & \includegraphics[width=\rdW]{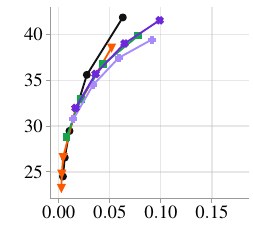} & \includegraphics[width=\rdW]{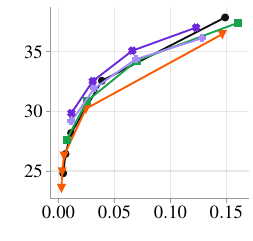} \\
\raisebox{\dimexpr0.5\rdH-0.5\height\relax}{\rdRowLabel{\texttt{test\_dispersed}}} & \includegraphics[width=\rdW]{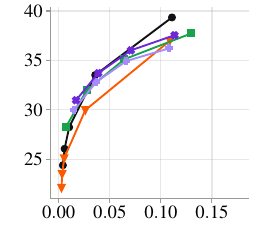} & \includegraphics[width=\rdW]{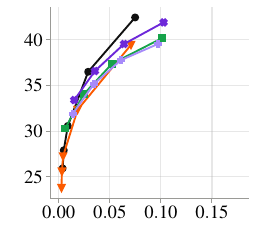} & \includegraphics[width=\rdW]{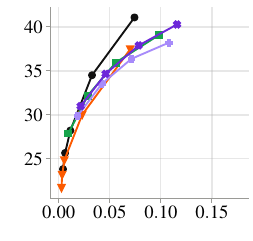} & \includegraphics[width=\rdW]{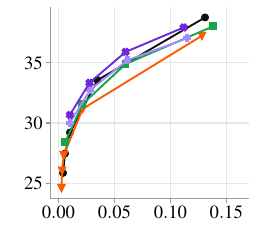} \\
\end{tabular}
\par\noindent\hspace*{\rdL}\makebox[\dimexpr\linewidth-\rdL\relax]{\rdRateLabel}
\par\vspace{1pt}\noindent\hspace*{\rdL}\includegraphics[width=\dimexpr\linewidth-\rdL\relax]{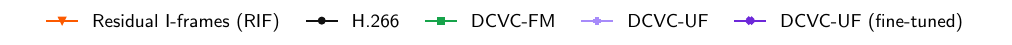}
\par\endgroup%

  \caption{\chg{PSNR rate--distortion for DCVC-UF before and after fine-tuning on each scene. Columns are scenes, rows are evaluation splits.}}
  \label{fig:rd_uf}
\end{figure*}

\chg{The DCVC-UF rows of Table~\ref{tab:t1a_main_results_(psnr)_cubic} report BD-rate on PSNR using cubic interpolation, and Figure~\ref{fig:rd_uf} shows the corresponding rate--distortion curves. Fine-tuning improves DCVC-UF on every scene and split, by 10 to 27 percentage points, and the improvement holds on \texttt{test\_after} and \texttt{test\_dispersed} as well as on \texttt{test\_within}. Even so, fine-tuned DCVC-UF beats H.266 on average only on Reef, and it stays far behind RIF on \texttt{test\_within} on every scene (\eg, $+1.2\%$ against $-58.0\%$ on Bridge). Outside the training window, it does better than RIF on Bridge, MadRiver, and Reef, and on Rane's \texttt{test\_dispersed} split.}

\chg{The DCVC-UF rows of Table~\ref{tab:t1c_main_results_(ms-ssim)_pchip}, which use PCHIP interpolation, show that the PSNR gains mostly do not carry over to MS-SSIM: fine-tuning changes DCVC-UF's BD-rate by less than 5 points on Bridge, MadRiver, and Rane, and improves it by 6 to 11 points on Reef. Overall, specializing a learned codec to a scene narrows its gap to H.266 but does not approach the in-window gains of RIF.}

\clearpage

\end{document}